%% file: main.tex
\documentclass[10pt,twocolumn,letterpaper]{article}

\usepackage[pagenumbers]{cvpr}

\usepackage{tikz}
\usetikzlibrary{arrows.meta,fadings}
\usepackage{titletoc}
\titlecontents{section}[0pt]{\small}{\thecontentslabel\hskip 1em}{}{\titlerule*[0.6pc]{.}\contentspage}
\definecolor{cvprblue}{rgb}{0.21,0.49,0.74}
\usepackage[pagebackref,breaklinks,colorlinks,allcolors=cvprblue]{hyperref}

\def\confName{CVPR}
\def\confYear{2027}

\title{GroundTeX: From Tagged PDF Compilation to\\ Faithful Training Data for Document Parsing}

\author{Pius Horn$^{1}$ \qquad Janis Keuper$^{1,2}$\\
$^{1}$Institute for Machine Learning and Analytics (IMLA), Offenburg University, Germany\\
$^{2}$University of Mannheim, Germany\\
{\tt\small pius.horn@hs-offenburg.de}
}

\begin{document}
\twocolumn[{%
\renewcommand\twocolumn[1][]{#1}%
\maketitle
\begin{center}
  \captionsetup{type=figure}
  \input{figures/teaser}
  \caption{\textbf{From LaTeX source to page annotations, via tagged PDF.} Left: GroundTeX enables tagging in the LaTeX source and wraps each table so that its source is embedded as well. Middle: LuaLaTeX compiles the paper into a tagged PDF whose structure tree links each heading, paragraph, formula, caption, and table to its content on the page; formulas and tables carry their LaTeX source. Right: using this structure tree, GroundTeX extracts each block's category, bounding box, reading order, and content. This allows us to produce accurate training targets for document parsing models without rendering, OCR, or alignment heuristics.}
  \label{fig:teaser}
\end{center}%
}]

\begin{abstract}
Many document parsing models are trained on vast amounts of arXiv papers, yet they still tend to drop content, scramble the reading order, and garble formulas and tables when parsing scientific documents. We show that many of these errors are already present in the annotations that prior pipelines derive from the LaTeX sources, and that models fine-tuned on these annotations reproduce them. We therefore propose a more reliable way to obtain such training data, based on LaTeX's recently introduced native PDF tagging. Originally developed for accessibility and document reuse, PDF tagging records which content on each page belongs to which paragraph, formula, or table in a structure tree. We introduce GroundTeX, a fully automated pipeline that compiles LaTeX sources into tagged PDFs and extracts page-level annotations from them: content blocks with bounding boxes in reading order, with formulas in LaTeX and tables in HTML. Applying it to CC-licensed arXiv papers, we provide over 1.2 million annotated pages of training data. On GroundTeX-Bench, a new benchmark of annotation faithfulness, GroundTeX produces about 7 to 26 times fewer errors than four prior pipelines, including DocGenome and NVIDIA's NVpdftex. At every tested scale, a vision-language model performs better on the scientific test pages of olmOCR-Bench and OmniDocBench when fine-tuned on GroundTeX than on equally sized datasets from prior pipelines. Tuning on just 50,000 GroundTeX pages already yields better results than training on 250,000 pages from any other pipeline. The code, dataset, and benchmark are available at \href{https://github.com/phorn1/groundtex}{github.com/phorn1/groundtex}.
\end{abstract}

\section{Introduction}

Scientific documents are a common source of training data for document parsing models. Training such models requires large amounts of annotated data, and LaTeX-authored documents are particularly well suited for generating it, because their source files provide a rich basis for deriving ground truth for the rendered pages. Since \textit{arXiv} publishes both the compiled PDFs and the corresponding LaTeX sources, a large corpus of such source--PDF pairs is readily available.

However, the LaTeX sources cannot be used as training targets directly, because they differ from the pages a model sees: comments and macro definitions vanish, citations and numbering resolve at compile time, and page breaks and float placement emerge only during typesetting. Turning arXiv source--PDF pairs into page-level training targets therefore requires identifying what appears on each page, in what order, and with what structure. Several pipelines have been developed for this purpose: those of \citet{blecher2024nougat} for \textit{Nougat} and of \citet{xia2024docgenome} for \textit{DocGenome}, as well as \textit{LaTeX Rainbow} \citep{duan2023latexrainbow,duan2025edittrans} and NVIDIA's \textit{NVpdftex} \citep{karmanov2025eclair}. Their methods differ fundamentally. We review them in \cref{sec:related-work}.

Despite this abundance of training data, benchmarks show that many document parsing models still struggle with scientific documents \citep{ouyang2025omnidocbench,poznanski2025olmocr}. Parsing errors are frequent: content is missing, the reading order is incorrect, and formulas and tables in particular are often transcribed incorrectly \citep{horn2026formulas,horn2026tables}.

\begin{figure*}[t]
\centering
\input{figures/pipeline-comparison}
\caption{\textbf{Reconstructing versus extracting page-level annotations.} Prior pipelines reconstruct what only the typesetter knows; GroundTeX reads it from the tagged PDF. The left panel shows the source and typeset output for a passage that spans two pages. Red highlights discrepancies between the annotations and the typeset pages. \Cref{sec:results} reports measured issue rates.}
\label{fig:pipeline-comparison}
\end{figure*}
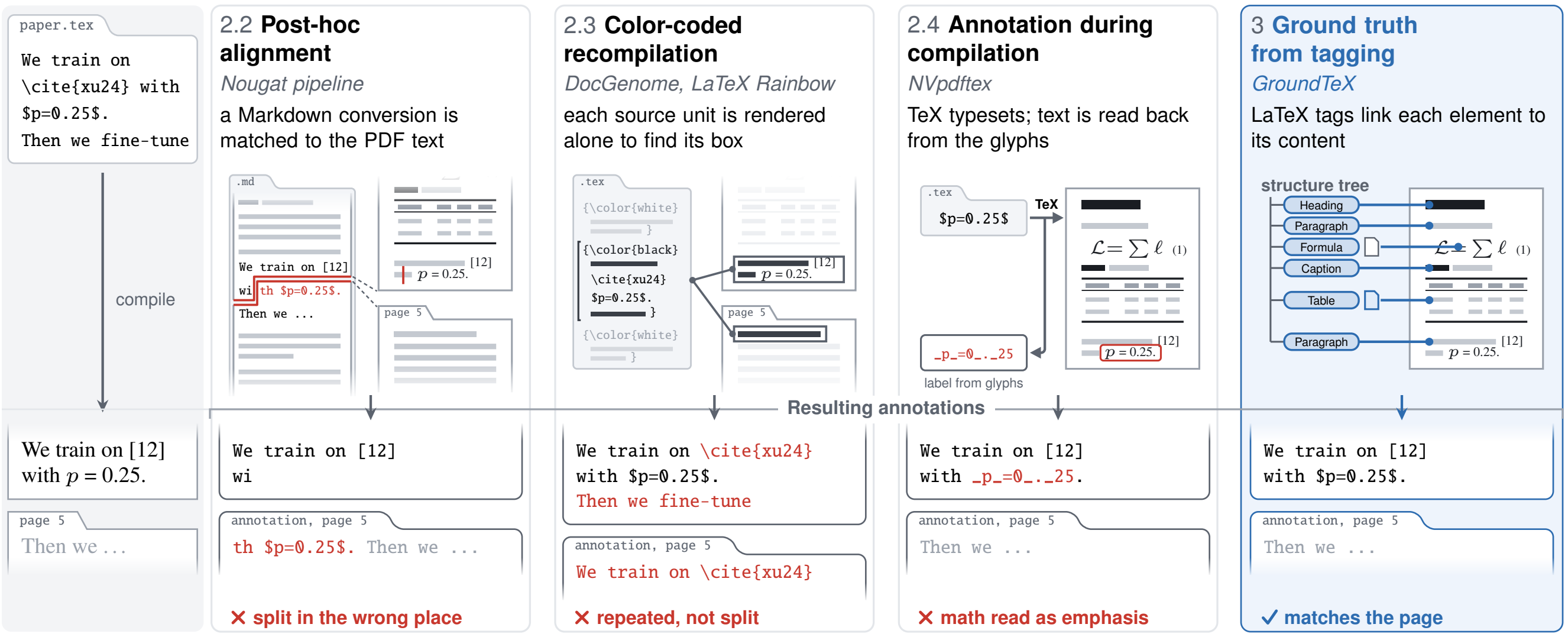

A lack of training data can hardly explain these failures. We therefore examine the annotations these pipelines produce and find numerous errors (\cref{sec:bench}). In many cases, the ground truth does not faithfully represent the rendered pages. The errors differ, but the cause is the same: every pipeline reconstructs information that only the typesetter has. \Cref{fig:pipeline-comparison} shows three examples. The Nougat pipeline places the page break inside a word, DocGenome repeats the full paragraph on both pages and keeps the \verb|\cite| command, and NVpdftex turns inline math into text with stray emphasis markers. These errors do not stay in the data, as models fine-tuned on the annotations inherit them (\cref{sec:training}).

Reconstruction becomes unnecessary once the typesetter itself records what it places on each page and with what structure. The LaTeX Project is developing native support for tagged PDF to make documents accessible and reusable \citep{mittelbach2024doceng,mittelbach2020tagpdf}. During compilation, LaTeX embeds a structure tree in the PDF that links each logical element, such as a paragraph, formula, or table, to the content typeset for it on each page. So far, tagging is production-ready only for documents whose packages all support it \citep{ltnews42}, but where it applies, it turns ground-truth construction from a reconstruction problem into an extraction problem.

We present \textit{GroundTeX}, a pipeline that uses this structure tree to extract page-level ground truth directly from tagged PDFs: blocks in reading order, with bounding boxes, formulas in LaTeX, and tables in HTML. \textit{GroundTeX} needs no rendering, OCR, or alignment heuristics.
In summary, our contributions are:
\begin{itemize}
\item \textbf{GroundTeX}, to our knowledge the first pipeline that derives training data for document parsing from the structure tree of tagged PDFs. It is fully automated and extracts page-level annotations instead of reconstructing them from the LaTeX source (\cref{sec:groundtex}). Applied to CC-licensed arXiv papers, it yields a dataset of over 1.2 million annotated pages.
\item \textbf{GroundTeX-Bench}, a benchmark that compares how faithfully source-derived annotations represent the rendered pages (\cref{sec:bench}). It shows that the errors of four prior pipelines are systematic: they result from the way each pipeline reconstructs the page. Their issue rates are about 7 to 26 times that of GroundTeX. While 91.5\% of GroundTeX's pages are free of reported issues, the strongest prior pipeline reaches only 58.4\%.
\item \textbf{Fine-tuning experiments} showing that models inherit the errors of their training labels (\cref{sec:training}). On the scientific pages of olmOCR-Bench and OmniDocBench, GroundTeX yields the best model at every training-set size, and training on 50k of its pages outperforms training on 250k pages from any prior pipeline.
\end{itemize}

\smallskip
\noindent\textbf{Code:} \href{https://github.com/phorn1/groundtex}{github.com/phorn1/groundtex}\\
\textbf{Dataset:} \href{https://huggingface.co/datasets/piushorn/groundtex}{huggingface.co/datasets/piushorn/groundtex}

\section{Related Work} \label{sec:related-work}

Ground truth derived from arXiv sources must connect the content of the LaTeX source to its place on the rendered page. Pipelines for layout annotation (\cref{sec:layout}) establish this connection only for bounding boxes and class labels. Pipelines for full page transcripts (\cref{fig:pipeline-comparison}) convert the source separately and align the result with the PDF text (\cref{sec:nougat}), color the source and locate the colors in the compiled pages (\cref{sec:docgenome}), or patch the TeX engine to emit annotations as it typesets (\cref{sec:nvpdftex}).

\subsection{Layout Annotation from LaTeX} \label{sec:layout}
Most pipelines for layout annotation rest on the same idea: color commands injected into the source make each element reappear in the compiled PDF in a color that encodes its label. \textit{TableBank} \citep{li2020tablebank}, \textit{DeepFigures} \citep{siegel2018deepfigures}, and \textit{SciBank} \citep{grijalva2022scibank} draw colored frames around elements and find them in the difference between two renders. \textit{DocBank} \citep{li2020docbank} reads each token's label from the character colors in the PDF's text layer. \textit{LaTeX Rainbow} \citep{duan2023latexrainbow} gives every token its own color, which points back to the token's position in the source. \textit{LaTeX2Layout} \citep{han2026latex2layout} instead measures each element with injected macros during compilation. DocGenome and LaTeX Rainbow (\cref{sec:docgenome}) carry the color mechanism over to transcripts. GroundTeX needs no such markers: the tagged PDF already links each element to its role and to its content on the page.

\subsection{Post-Hoc Alignment: Nougat Pipeline} \label{sec:nougat}
As early as 2017, \citet{bast2017benchmark} parsed arXiv sources into structured full text: one transcript per document, in source order rather than reading order, with no connection to individual pages. To train Nougat, \citet{blecher2024nougat} establish that connection by alignment. LaTeXML converts the LaTeX source to HTML, which is reduced to Markdown. Because this conversion has no information about the typeset result, the Markdown must be split into pages by matching it against the text of the compiled PDF. This matching is a cascade of heuristics: a bag-of-words classifier guesses a page for each paragraph, fuzzy string matching refines the page boundaries, and figures and tables are re-attached at the end of the page whose caption matches best. Pages where the matching remains poor are discarded. The labels are thus only as faithful as the heuristics that place them.

The corpus has never been released, but the pipeline is available, and its recipe has spread widely: \textit{GOT-OCR2.0} \citep{wei2024got}, \textit{CogAgent} \citep{hong2024cogagent}, \textit{TextHawk} \citep{yu2024texthawk}, and \textit{UNIT} \citep{zhu2024unit} run it to produce their page-level training targets, and \textit{Kosmos-2.5} \citep{lv2023kosmos}, \textit{GLM-4.5V} \citep{glmvteam2025glmv}, and \textit{DREAM} \citep{li2025dream} build Nougat-inspired pipelines around the same LaTeXML conversion.

\subsection{Color-Coded Recompilation:\texorpdfstring{\\}{ } DocGenome, LaTeX Rainbow} \label{sec:docgenome}
DocGenome \citep{xia2024docgenome} divides the source document into units such as paragraphs, equations, and tables and takes each unit's LaTeX code as its content. The annotated content therefore reflects the LaTeX input rather than the rendered page: citations and cross-references, for example, remain \verb|\cite| and \verb|\ref| commands. Like TableBank, DocGenome determines each unit's bounding box by comparing two renders: one with all units in white and one with only that unit in black. Units are ordered as they appear in the source. When a unit spans multiple pages, its full source is repeated on each page. Unlike the Nougat corpus, DocGenome has been released in full. \textit{MonkeyOCR} \citep{li2026monkeyocr} draws its reading-order supervision from it, and \textit{mPLUG-DocOwl2} \citep{hu2025docowl2}, \textit{Marten} \citep{wang2025marten}, \textit{Chimera} \citep{peng2025chimera}, \textit{PositionOCR} \citep{duan2026positionocr}, and \textit{OCRVerse} \citep{zhong2026ocrverse} train on its page, table, and formula annotations.

Originally built for layout annotation, LaTeX Rainbow has been extended to page transcripts \citep{duan2024bridging,duan2025edittrans}. The colors locate each token exactly, but the transcript around them is assembled by heuristics, which duplicate formulas and drop adjacent words (\cref{sec:error-modes}). Content that LaTeX generates during compilation, such as caption labels and citation numbers, receives no color and thus no pointer into the source \citep{duan2024bridging}. \textit{Dolphin} \citep{feng2025dolphin} trains on 0.5M arXiv documents processed with LaTeX Rainbow, and \textit{UniRec} \citep{du2026unirec} adopts its color alignment for the arXiv portion of its training corpus.

\subsection{Annotation during Compilation: NVpdftex} \label{sec:nvpdftex}
NVIDIA's NVpdftex, introduced with \textit{{\'E}clair} \citep{karmanov2025eclair}, moves the annotation into the compiler itself: a patched TeX Live toolchain intercepts the engine's typesetting events and emits per-page Markdown and layout annotations during compilation. Its output trains NVIDIA's model line from {\'E}clair through \textit{Llama Nemotron Nano VL} and \textit{Nemotron Nano V2 VL} to \textit{Nemotron Parse} \citep{nvidia2025nemotronnanovl,nvidia2025nemotronnanov2,chumachenko2025nemotronparse}, and \textit{LightOnOCR} \citep{taghadouini2026lightonocr} switched to it from a Nougat-style pipeline that proved too noisy for training. Moving annotation into the engine, however, does not eliminate reconstruction: TeX's typesetting events expose boxes and glyphs, but not document-level structures such as sections, formulas, and tables, so NVpdftex must recover them itself. GroundTeX, in contrast, extracts annotations from the structure recorded by the LaTeX Project's native tagging machinery.

\subsection{Model-Generated Labels} \label{sec:model-labels}
Not every model derives its labels from the source. A growing number instead have other models annotate their training pages. GPT-4o transcribes \textit{olmOCR}'s corpus \citep{poznanski2025olmocr}, Gemini~2.5~Pro labels MonkeyOCR's element crops \citep{li2026monkeyocr}, and \textit{MinerU} and GOT-OCR2.0 annotate \textit{DeepSeek-OCR}'s web crawl \citep{wei2025deepseekocr}. Others, such as \textit{dots.ocr} \citep{li2025dotsocr}, \textit{MinerU2.5} \citep{niu2025mineru}, and \textit{MonkeyOCRv2} \citep{liu2026monkeyocrv2}, distill teachers or pool expert models. Such labels are only as faithful as the models that produce them, and some of these models descend from the pipelines above. DeepSeek-OCR, for instance, learns from GOT-OCR2.0, which trained on data from the Nougat pipeline and, through further rounds of distillation and annotation, supervises models four generations downstream \citep{liu2025ppformulanet,cui2025paddleocrvl,dong2026qianfanocr,cui2026paddleocrvl15,wang2026mineru25pro,lu2026ovisocr2}. For real documents, source-derived ground truth is thus the only scalable route whose labels come from the document itself rather than from another model.

To our knowledge, no prior benchmark compares how faithfully the annotations of these source-derived pipelines represent the rendered pages. We introduce GroundTeX-Bench for this comparison.

\section{GroundTeX: Ground Truth from Tagging} \label{sec:groundtex}

GroundTeX turns an arXiv e-print into page-level ground truth. Each page is represented as an ordered sequence of blocks with categories, bounding boxes, and type-specific content, including formulas in LaTeX and tables in HTML built from their tagged rows and cells. The pipeline first patches the sources and compiles them into a tagged PDF with LuaLaTeX. It then extracts the annotations by combining the PDF's recorded document structure with the text and graphics drawn on each page.

\subsection{What a Tagged PDF Records} \label{sec:tagged-pdf}

A conventional PDF records how text and graphics appear on a page, but not necessarily their logical roles. Tagged PDF, standardized in ISO 32000 \citep{iso32000}, adds a structure tree that identifies headings, paragraphs, figures, tables, and formulas, and links them to rendered content. With the native tagging support that the LaTeX Project is developing around its \texttt{tagpdf} package, the macros and packages that typeset a document element also record its structure \citep{mittelbach2020tagpdf,mittelbach2024doceng,fischer2025tagging}.

A page's content stream records the operations that draw text and graphics. Tagged PDF groups these operations into marked-content sequences and links them to elements in the structure tree. The links refer to these sequences by marked-content identifiers (MCIDs), which are numbered per page. A paragraph that spans a page break refers to sequences on both pages. Each element is thus linked to its glyphs and graphics, and through them to its text and its position on the page. The content stream fixes the order in which text and graphics are drawn on the page (paint order), whereas the structure tree records the logical order of document elements.

For ordinary text, the linked glyphs provide the content as printed on the page, including numbering, resolved references, and citation labels. Formulas and tables, by contrast, encode part of their information in the spatial arrangement of their symbols and cells. Reducing their glyphs to a text sequence would lose this information. For formulas, LaTeX can embed the source code in the PDF and link it to the corresponding formula in the structure tree. For tables, the tree records how the content is organized into rows and cells, but the table's source code is not embedded.

\subsection{Compiling arXiv Sources into Tagged PDFs} \label{sec:tagged-compilation}

GroundTeX patches the arXiv sources and recompiles them with LuaLaTeX, the engine the LaTeX Project recommends for tagging. It inserts \verb|\DocumentMetadata| to enable tagging and formula-source embedding.

For tables, GroundTeX embeds the LaTeX source of supported tabular environments in the PDF. It attaches the source as an associated file to a wrapper in the structure tree that encloses LaTeX's native table tags (\cref{sec:pipeline-details}).

GroundTeX also wraps each TikZ drawing in a figure element, so that the drawing and its text labels form a single picture block. Apart from these wrappers, the patched sources retain the authors' typesetting instructions. Because LaTeX tagging is still under active development, GroundTeX pins the toolchain to a fixed snapshot (\cref{sec:toolchain}).

\subsection{Extracting Page-Level Annotations} \label{sec:extraction}

GroundTeX follows the links from the structure tree to the marked content (\cref{sec:tagged-pdf}) and groups that content by page. A paragraph that spans a page break therefore produces a separate block for the text on each page. Each block's bounding box is the smallest rectangle enclosing its linked content on that page. On 500 bench pages inspected by hand, every box but one fits its block (\cref{sec:bbox-review}).
\vspace{-0.30cm}
\paragraph{Mapping structure elements to blocks.}
GroundTeX derives each block's category from its role in the structure tree. There are nine categories: title, section header (with its level), text, caption, footnote, code, formula, table, and picture. Display formulas, figures, tables, and footnotes become separate blocks even when the tree nests them inside a paragraph. Most elements map directly to an output category, but tables, floats, and titles sometimes require additional context (\cref{sec:pipeline-details}).
\vspace{-0.30cm}
\paragraph{Block content.}
GroundTeX assembles the text of a block from its linked content. The tagged content includes interword spaces, even at line ends, and omits hyphens inserted at line breaks, so GroundTeX can usually join lines directly (\cref{sec:pipeline-details}). Inline formulas, text superscripts and subscripts, footnote marks, and bold and italic text are represented as labeled spans within the text. Inline formulas carry their LaTeX source. Citations keep their printed text.

For display formulas and tables, GroundTeX reads the LaTeX embedded during compilation (\cref{sec:tagged-compilation}). It expands author-defined macros in formula and table LaTeX and normalizes formulas (\cref{sec:pipeline-details}). Picture blocks carry only their bounding boxes.
\vspace{-0.30cm}
\paragraph{Tables.}
Besides its LaTeX, each table block carries HTML, which GroundTeX builds from the tagged rows and cells, using the text printed in each cell. It checks the embedded LaTeX against the tagged grid before using it to infer header rows and recover row spans (\cref{sec:pipeline-details}).

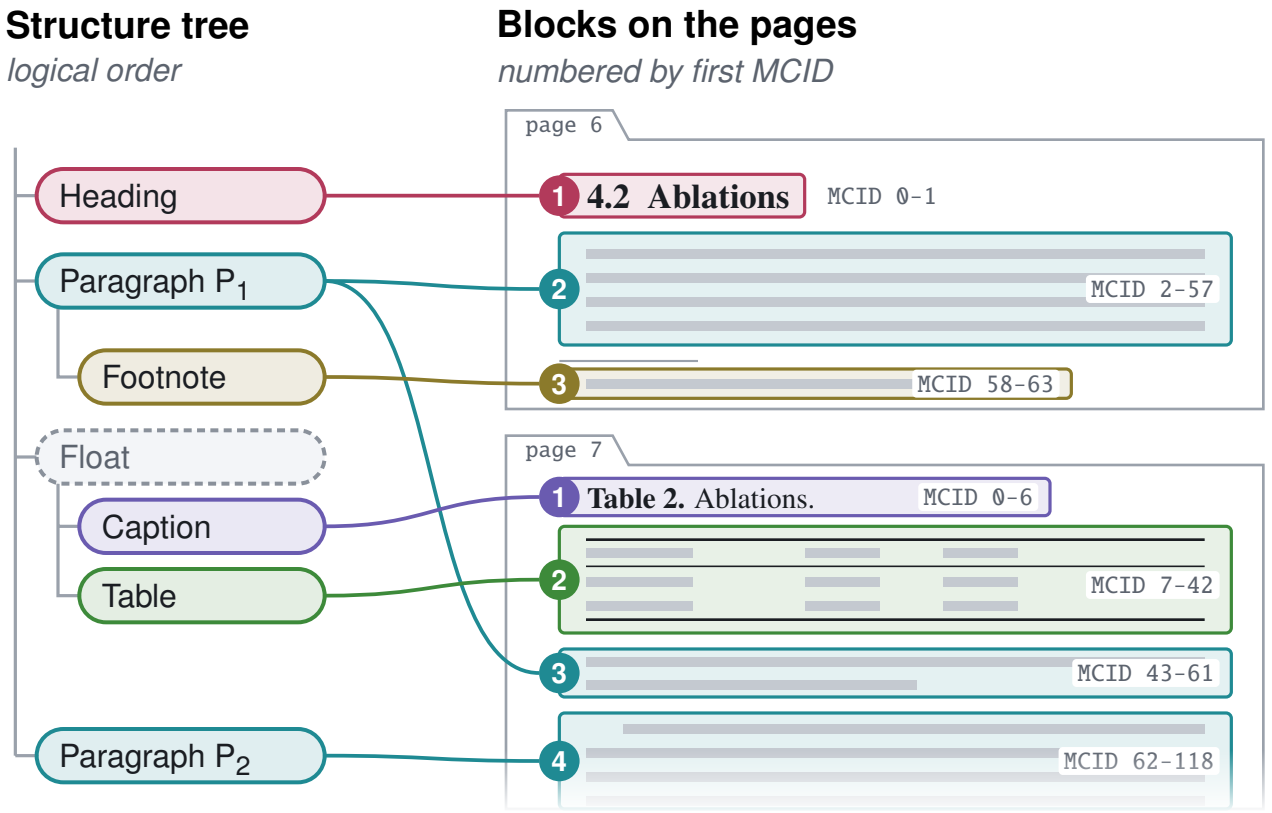
\begin{figure}[t]
\centering
\input{figures/reading-order}
\caption{\textbf{Reading order across a page break.} The structure tree lists the float after P\textsubscript{1}, but on page~7 its caption and table are blocks 1 and 2, ahead of the continuation of P\textsubscript{1} (block 3). MCID ranges are illustrative.}
\label{fig:reading-order}
\end{figure}
\vspace{-0.30cm}
\paragraph{Page-local reading order.}
A float can appear on the page ahead of text that precedes it in the structure tree (\cref{fig:reading-order}). With LuaLaTeX, \texttt{tagpdf} assigns MCIDs in paint order on each page after LaTeX resolves page breaks and float placement \citep{fischer2026tagpdf}. GroundTeX takes this paint order as the page's reading order and sorts the blocks by the MCID of their first visible content. PDF does not require paint order to match reading order \citep[clause~14.7]{iso32000}, but the audit finds only a single reading-order issue in GroundTeX's annotations (\cref{sec:error-modes}).

Within a page, GroundTeX splits paragraphs interrupted by floats, footnotes, or column breaks, so the interrupting blocks keep their place in the reading order, and marks the fragments so they can be rejoined (\cref{sec:pipeline-details}).
\vspace{-0.30cm}
\paragraph{Validity checks.} \label{sec:guards}
GroundTeX rejects the entire paper if a check fails during source preparation, compilation, or extraction (\cref{sec:groundtex-failures}). In a coverage run on arXiv papers with LaTeX sources, it produces page-level annotations for approximately 14\% of the papers.

\section{GroundTeX-Bench} \label{sec:bench}

GroundTeX-Bench compares how faithfully GroundTeX and the four prior pipelines that produce page transcripts annotate the pages of 50 arXiv papers (about 770 pages per pipeline). Assessing faithfulness requires a reference, yet no independent ground truth exists for these pages: producing such annotations is the very task the pipelines automate. We therefore use the rendered pages as the reference. As LLM judges have proven reliable for evaluating document parsers \citep{horn2026formulas,horn2026tables}, we employ one to flag discrepancies between each page and its annotation (\cref{sec:audit}). Evaluating the annotations rather than models trained on them lets us relate the errors to the mechanisms that produce them (\cref{sec:error-modes}).

\subsection{Benchmark Set} \label{sec:bench-set}

We draw CC-licensed arXiv papers from 2023 and 2024 at random, stratified into five subject areas (cs, math, physics, stat/eess, econ/q-bio/q-fin). Like GroundTeX (\cref{sec:guards}), each prior pipeline can fail on entire papers, and the affected papers differ. To evaluate all pipelines on the same papers, we retain the first 10 papers sampled per area for which all five produce annotations, 50 in total. The papers were sampled after GroundTeX's development and were not used to develop or tune it.

We compare GroundTeX with the Nougat pipeline, DocGenome, NVpdftex, and LaTeX Rainbow, each run from its public code at a fixed commit. We obtain LaTeX Rainbow's page transcripts from its \textit{EditTrans} extension \citep{duan2025edittrans}. Each pipeline's annotations refer to the pages of its own compilation of the paper, so we judge them against these pages. We represent each output as a single Markdown document per page, preserving all content, including embedded LaTeX and HTML, as the judge supports all three formats. The one exception concerns paragraphs that a float, a footnote, or a column break interrupts on a page: GroundTeX, DocGenome, and NVpdftex mark the resulting pieces, and for all three we merge them into one paragraph.

\subsection{Audit Protocol} \label{sec:audit}

\paragraph{Faithfulness criteria.}
An annotation is faithful to its page if it contains everything the page shows and nothing else, in reading order, with correct text, formulas, and tables. Annotations may omit running headers and footers, page numbers, emphasis, and the content of graphics, and may replace a graphic with a placeholder. A float or footnote that interrupts a paragraph may stand before or after it.
\vspace{-0.30cm}
\paragraph{LLM assessment.}
Claude Sonnet~5.5 checks each Markdown annotation against its page image under these criteria, using the same prompt for all pipelines (\cref{fig:judge-prompt}). It reports discrepancies as individual issues and assigns each a kind: missing content, spurious content, wrong text, wrong structure, or wrong reading order. Since the reliability of LLM judges varies with the model \citep{horn2026formulas,horn2026tables}, we selected this judge model after exploratory trials in which less expensive models frequently flagged correct passages.
\vspace{-0.30cm}
\paragraph{Metrics.}
The judge's verdict on each page is thus binary: \emph{clean} if it reports no issue, that is, finds the page faithful, and \emph{flagged} otherwise. We report the share of clean pages (\emph{clean share}) and the reported issues per 100 judged pages (\emph{issue rate}), overall and by kind. Pages that a prior pipeline leaves without annotation are not judged. We compute 95\% bootstrap intervals, given in brackets, from 2,000 samples drawn with replacement at the paper level, since pages of the same paper are not independent.

\subsection{Results} \label{sec:results}

\begin{figure*}[t]
\centering
\includegraphics[width=\textwidth]{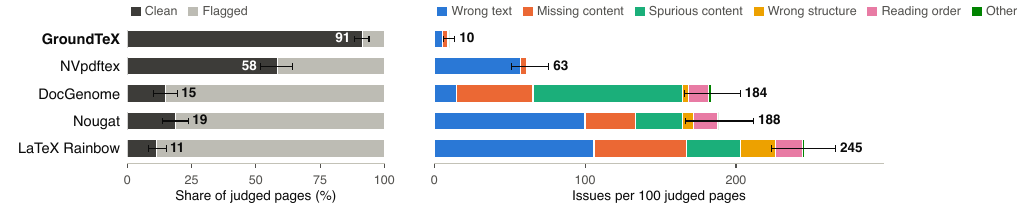}
\caption{\textbf{Page outcomes and issues per pipeline} on GroundTeX-Bench, as reported by the LLM judge. Left: share of judged pages that are clean or flagged. Right: issues per 100 judged pages, by kind. Whiskers: 95\% bootstrap intervals of clean share and issue total.}
\label{fig:bench-results}
\end{figure*}

GroundTeX has the highest clean share and the lowest issue rate (\cref{fig:bench-results}): 91.5\% [88.3, 94.1] of its pages are clean, with 9.5 [6.3, 13.6] issues per 100 pages. NVpdftex, the strongest prior pipeline, has a clean share of 58.4\% [51.9, 64.3] and an issue rate of 63.0 [51.4, 76.0] per 100 pages, approximately seven times GroundTeX's rate. The other three have issue rates 19 to 26 times GroundTeX's rate.

These numbers are the judge's raw reports. A blind manual review of all flagged GroundTeX pages and a sample of flagged pages from each prior pipeline (\cref{sec:manual-review}) confirms 61 of GroundTeX's 75 reported issues (81.3\%) and at least 90.7\% of the reviewed issues for each prior pipeline, so correcting for false alarms would only widen the gap.

\subsection{Error Modes} \label{sec:error-modes}

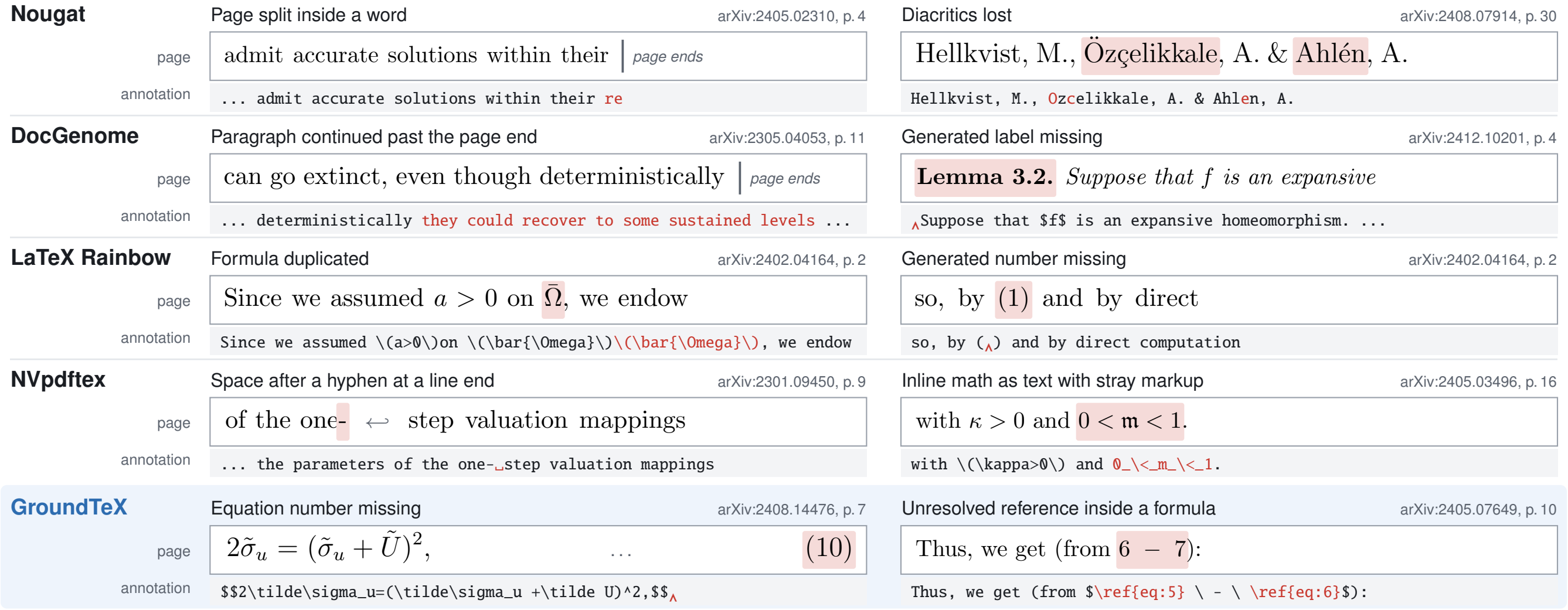
\begin{figure*}[t]
\centering
\input{figures/error-examples}
\caption{\textbf{Typical errors per pipeline.} Two qualitative examples per pipeline, each as an excerpt of the page above the given annotation. Red marks where the annotation departs from the page, on the excerpt and in the annotation; a caret marks omitted content. All ten issues are confirmed in the manual review (\cref{sec:manual-review}). The excerpts come from the CC-licensed arXiv papers named above them.}
\label{fig:error-examples}
\end{figure*}

\paragraph{Prior pipelines.}
The errors of each prior pipeline follow from the way it reconstructs the page (\cref{sec:related-work}); \cref{fig:error-examples} shows two examples per pipeline. The Nougat pipeline's splitter discards 53.3\% of the pages. On the remaining ones, the page boundaries are approximate: annotations break off or begin inside a sentence, sometimes inside a word, or carry text from an adjacent page, and captions appear at the end of the page instead of beside their float. The text itself comes from the LaTeXML conversion rather than from the page, so diacritics are lost, section numbers are missing, and citation numbers differ from the printed ones.

DocGenome keeps a unit's full source on every page the unit touches, so 67.5\% of its judged pages contain spurious content, mostly the remainder of a paragraph that continues on an adjacent page. Its source-based content also lacks what LaTeX generates during compilation: theorem and proof labels are missing, and references remain \verb|\ref| keys. Author blocks and reference lists are absent. LaTeX Rainbow duplicates formulas and symbols and drops words next to them. Text generated during compilation is not color-coded and is therefore omitted, including section numbers, theorem numbers, and cross-reference numbers. Its transcript generator stops at the first page with only references, which leaves 20.6\% of its pages without annotation, including appendices that follow the reference list.

NVpdftex's errors occur almost exclusively in the text it reconstructs from the engine's boxes and glyphs: 90\% of its issues are wrong text, found on 39.9\% of its judged pages. A compound broken at its hyphen across lines keeps a space after the hyphen, inline math becomes text with stray emphasis markers, such as \texttt{\_C\_<sup>1\_,\_1</sup>} for $C^{1,1}$, and symbols it cannot map to LaTeX appear as \verb|\unknown|.
\vspace{-0.30cm}
\paragraph{GroundTeX.}
Of the 61 GroundTeX issues confirmed in the manual review (\cref{sec:manual-review}), 22 are missing equation numbers: a display formula's LaTeX source does not contain the number that LaTeX prints beside it. Eight more are \verb|\ref| and \verb|\eqref| commands that authors placed inside formulas and that remain in the formula source. Most of the rest concern inline markup and spacing: misplaced emphasis markers, missing spaces where lines are joined and in citations, and one name with a broken accented character. Two algorithms are flattened into paragraphs, and five abstracts lack their heading. The judge reports no spurious content for GroundTeX and a single reading-order issue.

\section{Fine-Tuning on Pipeline Annotations} \label{sec:training}

\begin{figure*}[t]
\centering
\includegraphics[width=0.9\textwidth]{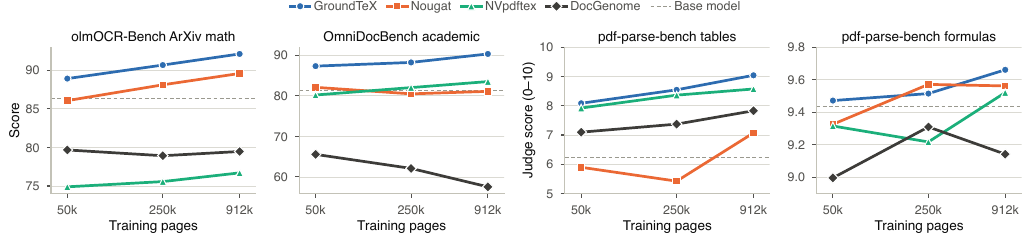}
\caption{\textbf{Scores after fine-tuning on each pipeline's annotations.} Qwen3.5-2B-Base fine-tuned on 50k, 250k, and 912k pages from each pipeline, with pages that contain figures removed. olmOCR-Bench and OmniDocBench are restricted to their scientific pages. At 50k, each point is the mean of two seeds. The dashed line is the base model without fine-tuning. The formula panel shows a narrower range.}
\label{fig:training-results}
\end{figure*}

\begin{table}[t]
\centering
\footnotesize
\setlength{\tabcolsep}{1.8pt}
\begin{tabular}{@{}llcccc@{}}
\toprule
& & olmOCR & ODB & \multicolumn{2}{c}{pdf-parse-bench} \\
\cmidrule(l){5-6}
Pages & Training data & ArXiv math & academic & Tables & Formulas \\
\midrule
50k & GroundTeX & \textbf{88.9}\,{\scriptsize$\pm$0.5} & \textbf{87.3}\,{\scriptsize$\pm$0.7} & \textbf{8.09}\,{\scriptsize$\pm$0.02} & \textbf{9.47}\,{\scriptsize$\pm$0.03} \\
 & Nougat & 86.1\,{\scriptsize$\pm$0.2} & 82.1\,{\scriptsize$\pm$0.9} & 5.90\,{\scriptsize$\pm$0.22} & 9.33\,{\scriptsize$\pm$0.06} \\
 & NVpdftex & 74.9\,{\scriptsize$\pm$0.1} & 80.2\,{\scriptsize$\pm$0.2} & 7.92\,{\scriptsize$\pm$0.13} & 9.32\,{\scriptsize$\pm$0.06} \\
 & DocGenome & 79.7\,{\scriptsize$\pm$0.3} & 65.6\,{\scriptsize$\pm$1.6} & 7.10\,{\scriptsize$\pm$0.06} & 9.00\,{\scriptsize$\pm$0.00} \\
\midrule
250k & GroundTeX & \textbf{90.7} & \textbf{88.2} & \textbf{8.55} & 9.52 \\
 & Nougat & 88.1 & 80.5 & 5.42 & \textbf{9.57} \\
 & NVpdftex & 75.6 & 82.0 & 8.36 & 9.22 \\
 & DocGenome & 78.9 & 62.1 & 7.37 & 9.31 \\
\midrule
912k & GroundTeX & \textbf{92.1} & \textbf{90.3} & \textbf{9.04} & \textbf{9.66} \\
 & Nougat & 89.6 & 81.1 & 7.07 & 9.56 \\
 & NVpdftex & 76.7 & 83.5 & 8.57 & 9.52 \\
 & DocGenome & 79.5 & 57.6 & 7.83 & 9.14 \\
\midrule
\multicolumn{6}{@{}l}{\emph{Without fine-tuning}} \\
 & Qwen3.5-2B-Base & 86.3 & 81.4 & 6.23 & 9.43 \\
 & Qwen3.5-2B & 83.2 & 84.0 & 6.28 & 9.66 \\
\bottomrule
\end{tabular}
\caption{\textbf{Document parsing performance after fine-tuning} Qwen3.5-2B-Base on each pipeline's annotations (setup as in \cref{fig:training-results}). At 50k pages, scores are the mean of two seeds $\pm$ half their difference. pdf-parse-bench ratings are on a 0--10 scale. ODB stands for OmniDocBench. Bold: best fine-tuned result per size and metric. Bottom: the base model and its post-trained variant without our fine-tuning.}
\vspace{-0.30cm}
\label{tab:training-results}
\end{table}

To test whether these differences in faithfulness carry over to trained models, we fine-tune one vision-language model on each pipeline's annotations (details in \cref{sec:training-details}).
\vspace{-0.30cm}
\paragraph{Training data.}
We compare four pipelines on training sets of equal size. GroundTeX, the Nougat pipeline, and NVpdftex run on a shared pool of CC-licensed and public-domain arXiv papers, and for DocGenome we use the dataset released by its authors. We omit LaTeX Rainbow because no public transcript dataset is available and generating one at this scale is too costly. Before sampling, we filter each corpus in two ways. We remove all pages that contain figures (22--33\% per corpus), because models trained with figure placeholders tend to return only a placeholder for image-like pages. We also remove all identified overlaps with the evaluation benchmarks (\cref{sec:training-details}). This leaves 912k of GroundTeX's 1.2M pages, which sets the largest size. From each filtered corpus, we sample nested sets of 50k, 250k, and 912k pages.
\vspace{-0.30cm}
\paragraph{Training.}
All runs start from a pre-trained Qwen3.5-2B-Base \citep{qwen2026qwen35base} model, which has no OCR post-training, and update all parameters for one epoch using the same training settings (\cref{sec:training-details}). We select these settings in a pilot on 100k NVpdftex pages by validation loss on held-out NVpdftex papers, so they favor, if anything, a prior pipeline. At 50k pages, we train each pipeline with two random seeds to estimate the variation between runs.
\vspace{-0.30cm}
\paragraph{Evaluation.}
We evaluate on the scientific pages of three benchmarks that score with different methods: formula unit tests on the 522 pages of the ArXiv math split of \textit{olmOCR-Bench} \citep{poznanski2025olmocr}, the overall score (combining text, formula, and table metrics) on the 206 English academic pages of \textit{OmniDocBench} v1.6 \citep{ouyang2025omnidocbench}, and LLM-judge ratings of tables and formulas on \textit{pdf-parse-bench} \citep{horn2026formulas,horn2026tables}. Below, olmOCR-Bench and OmniDocBench refer to these subsets, not to the full benchmarks. All models are scored with the same harness (\cref{sec:training-details}). We also score the base model, the post-trained Qwen3.5-2B, and the leading open-weight parsing models (\cref{sec:reference-models}).
\vspace{-0.30cm}
\paragraph{Results.}
GroundTeX yields the best model at every size on both olmOCR-Bench ArXiv math and OmniDocBench academic (\cref{fig:training-results,tab:training-results}). Its lead over the next-best pipeline is at least 2.5 points on ArXiv math and at least 5.2 on OmniDocBench academic, more than the spread between seeds. Its 50k model already outperforms every 250k model of the prior pipelines and, on OmniDocBench academic, every 912k model as well. GroundTeX is also the only pipeline whose models beat the base model on both benchmarks, and from 50k pages on they also beat the post-trained Qwen3.5-2B. GroundTeX's models improve with every increase in size, whereas DocGenome's decline on OmniDocBench academic.

On OmniDocBench academic, GroundTeX leads on each component metric at every size: text, formulas, and tables (\cref{tab:odb-components}). The margin is largest on tables: GroundTeX's models match the base model's TEDS of 71.3 at 50k and 250k and raise it to 78.0 at 912k, while every model of the prior pipelines falls to 62.6 or below. pdf-parse-bench, whose judge accepts tables in any format, confirms this: GroundTeX has the best table score at every size, while formula scores lie close together for all pipelines (9.22--9.57 at 250k).

The models of the prior pipelines inherit the label errors of \cref{sec:error-modes}. Some of these errors can only come from the labels (\cref{sec:inherited-details}): NVpdftex's models write \verb|\unknown| in place of symbols on 18.8\% of the olmOCR-Bench ArXiv math pages, and DocGenome's models keep \verb|\cite| and \verb|\ref| commands on 90.8\%. For NVpdftex, inherited errors directly lower the ArXiv math score. Of the 514 tests that the GroundTeX 250k model passes and the NVpdftex 250k model fails, 171 fail because the formula is written as formatted text, as in NVpdftex's labels, and 61 because of \verb|\unknown|.

\section{Limitations}

\paragraph{Coverage.}
Only about 14\% of the attempted arXiv papers enter the dataset (\cref{sec:guards}). Many LaTeX packages do not support tagging yet, or support it only in part \citep{ltnews42}. Papers that use such packages compile with errors or with broken tagging and are filtered out. We expect this effect to be temporary, as more packages are being adapted to tagging.
\vspace{-0.30cm}
\paragraph{Remaining errors.}
Occasional issues remain in GroundTeX's annotations (\cref{sec:error-modes}). These are mainly associated with page furniture that is not tagged along with the content: page numbers, running headers, equation numbers, and, in rare cases, template-generated text that appears as an artifact in the tagged PDF and that GroundTeX cannot process properly.
\vspace{-0.30cm}
\paragraph{Figures.}
Figures and TikZ drawings are annotated with bounding boxes only. For training document parsing models, we recommend either excluding pages with figures, as we do in \cref{sec:training}, or annotating the figures separately.

\section{Conclusion}

We have introduced GroundTeX, a pipeline that extracts page-level annotations from tagged PDFs instead of reconstructing them from the LaTeX source. On GroundTeX-Bench, its annotations contain far fewer errors than those of four prior pipelines, and on the scientific pages of olmOCR-Bench and OmniDocBench, a model fine-tuned on them outperforms models fine-tuned on equally sized sets from prior pipelines.
\section*{Acknowledgments}
This work has been supported by the German Federal Ministry of Research, Technology, and Space (BMFTR) in the program ``Forschung an Fachhochschulen in Kooperation mit Unternehmen (FH-Kooperativ)'' within the joint project \textit{LLMpraxis} under grant 13FH622KX2.

\section*{LLM Usage Statement}
We used LLMs, mainly Anthropic's Claude Opus models, as assistants for programming, for steering the training experiments, for discovering related work, for creating the figures, and for wording the text. An LLM is also part of the evaluation: Claude Sonnet~5.5 is the judge of GroundTeX-Bench (\cref{sec:audit}). The authors verified all code, results, citations, and text and take full responsibility for the content.

{
    \small
    \bibliographystyle{ieeenat_fullname}
    \bibliography{main}
}

\clearpage
\twocolumn[\centering\Large\textbf{\thetitle}\\\vspace{0.5em}Appendix\\\vspace{1.0em}]
\appendix
\crefalias{section}{appendix}

\startcontents[supplement]
\noindent\textbf{Contents}\par\smallskip
\printcontents[supplement]{}{1}{\setcounter{tocdepth}{1}}

\section{Toolchain and Run Configuration} \label{sec:toolchain}

GroundTeX compiles with TeX Live 2026, frozen at the tlnet snapshot of 2026-10-08 (LaTeX 2026-06-01, tagpdf~1.0g, LuaHBTeX~1.24.0). The only exception is the luamml package, which we pin to the older revision r78219 because the newer version records incorrect text for some Greek letters. GroundTeX rejects papers whose compilation takes more than 600 seconds. The prior pipelines run in containers built from their public code at fixed commits, each with its own TeX installation.

The benchmark repository\footnote{\url{https://github.com/phorn1/groundtex-bench}} documents all versions, patches, and time limits. It also includes the sampling script for the benchmark set and its random seed.

\section{GroundTeX Implementation Details} \label{sec:pipeline-details}

\paragraph{Table wrapper.}
GroundTeX inserts the wrapper (\cref{sec:tagged-compilation}) into the source around each \texttt{tabular}, \texttt{tabular*}, and \texttt{tabularx} environment. An enclosing \verb|\resizebox|, \verb|\scalebox|, or \verb|\parbox| is wrapped as well, because a wrapper placed inside the box does not enclose the native table tags. Several tabulars in one float, such as side-by-side tables, share one wrapper, and GroundTeX assigns their sources in order to the native table tags within it.

\paragraph{Block mapping.}
A run-in head, like the one that opens this paragraph, becomes part of the paragraph's text. GroundTeX emits table blocks only for the tabulars it wrapped during source preparation, because authors also use tabular layouts to arrange author names or other text. A float without a figure, table, or caption, such as a text-only algorithm, becomes a single text block. When a template typesets the title as an ordinary paragraph, GroundTeX identifies it by comparing the paragraphs on the first page with the title in the PDF metadata.

\paragraph{Inline markup and formulas.}
Bold and italic text is identified from the fonts of the printed characters, the other inline spans from the structure tree. Macro definitions are collected from the paper's source files. Normalization drops labels and tags from formulas and rewrites display environments for \texttt{\$\$} delimiters, e.g., \texttt{align} as \texttt{aligned}.

\paragraph{Table headers and row spans.}
The structure tree records a table's rows and cells, but not which rows form the header or which cells span several rows. GroundTeX takes both from the embedded LaTeX. The header consists of the rows above the first horizontal rule that has rows on both sides, typically the \verb|\midrule| under the column titles. A \verb|\multirow| cell appears in the tree as an ordinary cell with empty cells in the rows below it. GroundTeX merges it with these cells, up to the number of rows that the \verb|\multirow| declares. Both steps apply only when the LaTeX matches the tree, for instance in the number of rows. Otherwise, the table keeps its tagged rows and cells, with no header marked and no cell spanning several rows.

\paragraph{Paragraph fragments.}
On a page, a paragraph can be interrupted by a column break, a float, or the footnotes at the bottom of a column. GroundTeX emits a separate text block for each fragment, so that each block has a tight bounding box and the float or footnote keeps its place in the reading order. GroundTeX recognizes a float or footnote by the paint order, in which its content is drawn between two parts of the paragraph. It recognizes a column break by where the text is printed: the paragraph reaches the bottom of one column, and its next line starts higher up in the column to its right. GroundTeX flags such fragments as parts of one paragraph, so that users can restore the complete paragraph.

\paragraph{Whitespace.}
LuaLaTeX records the spaces between words as characters in the PDF, and GroundTeX keeps them as they are when it extracts a block's text. It changes the spacing in only three cases. First, a line can end without a space. This happens when TeX breaks a line inside a URL, which contains no space, and when the author forces a line break with \verb|\\|, where TeX removes the space. GroundTeX joins the lines directly at a URL and inserts a space at a forced break. Second, spacing commands such as the \verb|\quad| after a heading number leave a wide gap but no space character, so GroundTeX inserts one. Third, a template can cancel a space with negative spacing, so that the space is recorded but no gap is printed. GroundTeX removes such a space.

\section{Why GroundTeX Rejects Papers} \label{sec:groundtex-failures}

\paragraph{Rejection criteria.}
During source preparation, GroundTeX rejects papers without a unique main file and papers in which it cannot wrap a table or TikZ drawing (\cref{sec:pipeline-details}). Compilation must finish within the configured time limit, produce a PDF, and leave no LaTeX errors in the log (\cref{sec:toolchain}). GroundTeX then checks the PDF for incomplete tagging and rejects the paper, for example, if headings lack their tags. During extraction, it rejects papers in which a formula or table breaks across pages or a table cannot be recovered completely.

\paragraph{Rejection causes.}
The most common cause of rejection is that LaTeX reports an error during compilation. It accounts for 84\% of the rejections among the papers drawn for the benchmark set (\cref{sec:bench-set}). These errors already occur when GroundTeX only enables tagging and makes no other change to the source. They can have three causes: the paper was written for an older TeX distribution, it does not compile with LuaLaTeX, or it uses packages that are incompatible with tagging. The remaining rejections are spread over the other checks described above, none of which accounts for more than 4\%.

\section{Manual Review of Judge Reports} \label{sec:manual-review}

\begin{table}[t]
\centering
\footnotesize
\begin{tabular}{@{}lrrr@{}}
\toprule
Pipeline & Reviewed pages & Reviewed issues & Confirmed \\
\midrule
GroundTeX & 67 of 67 & 75 & 81.3\% \\
NVpdftex & 40 of 315 & 54 & 90.7\% \\
Nougat & 40 of 296 & 95 & 98.9\% \\
DocGenome & 40 of 593 & 81 & 98.8\% \\
LaTeX Rainbow & 40 of 528 & 108 & 100.0\% \\
\bottomrule
\end{tabular}
\caption{\textbf{Manual review of the judge's reports.} Reviewed pages among all flagged pages, the issues the judge reports on them, and the share of these issues that the review confirms.}
\label{tab:manual-review}
\end{table}

\paragraph{Protocol.}
We manually review all GroundTeX pages with reported issues. To limit review time, we draw a seeded random sample of 40 such pages from each prior pipeline. On each selected page, one author checks every reported issue against the page image and annotation using the faithfulness criteria (\cref{sec:audit}), marking it as confirmed or as a false alarm. Pages appear in a single queue in random order, with pipeline names hidden. All judge reports and review decisions are included in the benchmark repository.

\paragraph{Results.}
\Cref{tab:manual-review} lists the share of reviewed issues that the review confirms. Of the 21 false alarms, 17 stem from errors in the papers themselves, such as typos or unbalanced parentheses in formulas: the annotation reproduces the error as printed, and the judge reports the corrected form. The other four are judge misreadings or concern content that the criteria leave optional. Scaling each pipeline's issue rate by its confirmed share would lower GroundTeX's rate by 19\% and the other pipelines' rates by at most 9\%, so the factors between GroundTeX and the prior pipelines in \cref{sec:results} would only increase.

\section{Manual Review of Bounding Boxes} \label{sec:bbox-review}

GroundTeX-Bench judges only the page transcripts. To check the bounding boxes, one author viewed 500 GroundTeX pages from the bench set with all block boxes drawn over the page image. On 499 pages, every box fits its block. On the remaining page, an embedded image has a wide white margin, and the paper's authors moved the text below it up into this margin with a negative \verb|\vspace|. The picture box spans the whole image, margin included, and therefore overlaps the boxes of that text.

\section{Training and Evaluation Details} \label{sec:training-details}

\subsection{Training Data}

\paragraph{Source pool.}
GroundTeX, the Nougat pipeline, and NVpdftex run on all arXiv papers from April 2007 to July 2026 that have LaTeX sources and a CC~BY, CC~BY-SA, or CC0 license or a public-domain dedication. This pool contains 553,400 papers. The sources come from the Hugging Face dataset \texttt{secemp9/arxiv-complete}\footnote{\url{https://huggingface.co/datasets/secemp9/arxiv-complete}}, a snapshot of arXiv from September 2026. The three pipelines accept approximately 14\%, 40.6\%, and 81.7\% of the pool papers and yield 1.2M, 1.4M, and 8.1M annotated pages, respectively. For DocGenome, we use the dataset as published by its authors (6.8M pages from 2007 to 2022). We render the page images of the three pipelines from each pipeline's own PDF at 200 dpi and store them as JPEG, matching the public DocGenome images.

\paragraph{Figure pages.}
When we first trained on labels with figure placeholders, the models returned only a placeholder for content they took for an image, such as scanned pages or tables in layouts not seen in training. To prevent this, we exclude from each training set all pages on which its pipeline reports at least one figure. This removes 24\% of the GroundTeX, 28\% of the NVpdftex, 33\% of the DocGenome, and 22\% of the Nougat pages.

\paragraph{Decontamination.}
We remove the papers of all three evaluation benchmarks from the training sets. pdf-parse-bench draws its pages from December 2025, so we remove all papers from this month. For olmOCR-Bench, we remove the 522 source papers of its ArXiv math split by arXiv ID. OmniDocBench pages carry no source IDs, so we search all training pages for word sequences from the OmniDocBench ground truth and check the matches by hand. This removes 16 papers: 12 that contain an OmniDocBench page and 4 near-duplicates.

\subsection{Training}

\paragraph{Splits and sampling.}
In every dataset, the same 1\% of papers, selected by a hash of the arXiv ID, are held out for validation. To draw a training set of a given size, we sort the remaining pages by a hash of seed, paper, and page and take the first pages in this order, so smaller training sets are prefixes of larger ones. The largest size, 912k, holds all 912,217 GroundTeX training pages that remain after filtering. The other pipelines contribute a sample of the same size.

\paragraph{Hyperparameters.}
We train with ms-swift \citep{zhao2025swift}, using 64 pages per step, a learning rate of $5\times10^{-5}$, and a cosine schedule with 3\% warmup. Each page image is resized to at most 1.83M pixels, which corresponds to 1540 pixels on the long edge of a Letter page, and we apply no augmentation. Every page comes with the same prompt, ``Convert this page to Markdown.'' In the pilot, a higher resolution of 2200 pixels lowered the validation loss further, but at 2.4 times the compute.

\subsection{Evaluation}

\paragraph{Inference.}
We evaluate the fine-tuned models, the base model, and the post-trained Qwen3.5-2B with the same harness. All of them run in vLLM with greedy decoding, at most 8,192 output tokens, and the image size used in training. An output counts as a loop if its zlib compression ratio is below 0.13 \citep{taghadouini2026lightonocr}. We generate such a page again with top-p 0.9 at temperatures 0.2, 0.5, and 0.8 until the output no longer loops, and keep the last attempt. pdf-parse-bench is scored with the extraction model and judges of its published leaderboard.

\paragraph{Output normalization.}
Models differ in output format in ways that the benchmarks count as errors, so every output passes the same normalization before scoring. It removes a code fence around the whole output, wraps bare display environments in \texttt{\$\$}, drops the numbering commands \verb|\label|, \verb|\tag|, \verb|\nonumber|, and \verb|\notag|, and rewrites \verb|\mbox| and \verb|\ensuremath|, which the KaTeX renderer of olmOCR-Bench does not support. The normalization mainly acts on the two models without fine-tuning, which enclose a large share of their outputs in a code fence, and on the DocGenome models, where it changes about one in five outputs. For the other pipelines, fewer than 1\% of the outputs change.

\paragraph{OmniDocBench components.}
The OmniDocBench academic score in \cref{tab:training-results} combines three metrics. Following the benchmark, it is the mean of a text score, the formula CDM, and the table TEDS, where the text score is $100\,(1 - d)$ for the text edit distance $d$. \Cref{tab:odb-components} reports the three metrics separately.

\begin{table}[t]
\centering
\footnotesize
\setlength{\tabcolsep}{3pt}
\begin{tabular}{@{}llccc@{}}
\toprule
& & Text & Formula & Table \\
Pages & Training data & edit $\downarrow$ & CDM $\uparrow$ & TEDS $\uparrow$ \\
\midrule
50k & GroundTeX & \textbf{0.042}\,{\scriptsize$\pm$0.007} & \textbf{94.8}\,{\scriptsize$\pm$1.1} & \textbf{71.3}\,{\scriptsize$\pm$0.2} \\
 & Nougat & 0.053\,{\scriptsize$\pm$0.003} & 93.3\,{\scriptsize$\pm$0.4} & 58.3\,{\scriptsize$\pm$2.9} \\
 & NVpdftex & 0.088\,{\scriptsize$\pm$0.015} & 90.8\,{\scriptsize$\pm$0.2} & 58.6\,{\scriptsize$\pm$1.0} \\
 & DocGenome & 0.360\,{\scriptsize$\pm$0.004} & 89.8\,{\scriptsize$\pm$1.9} & 42.9\,{\scriptsize$\pm$2.5} \\
\midrule
250k & GroundTeX & \textbf{0.038} & \textbf{97.5} & \textbf{71.1} \\
 & Nougat & 0.059 & 95.4 & 51.9 \\
 & NVpdftex & 0.067 & 90.1 & 62.6 \\
 & DocGenome & 0.356 & 87.9 & 34.0 \\
\midrule
912k & GroundTeX & \textbf{0.039} & \textbf{96.8} & \textbf{78.0} \\
 & Nougat & 0.067 & 95.7 & 54.3 \\
 & NVpdftex & 0.059 & 94.0 & 62.5 \\
 & DocGenome & 0.393 & 83.8 & 28.2 \\
\midrule
\multicolumn{5}{@{}l}{\emph{Without fine-tuning}} \\
 & Qwen3.5-2B-Base & 0.177 & 90.6 & 71.3 \\
 & Qwen3.5-2B & 0.106 & 91.2 & 71.3 \\
\bottomrule
\end{tabular}
\caption{\textbf{OmniDocBench academic by metric} for the models of \cref{tab:training-results}. At 50k pages, scores are the mean of two seeds $\pm$ half their difference. Bold: best fine-tuned result per size and metric.}
\label{tab:odb-components}
\end{table}

\section{Comparison with Leading Open-Weight Models} \label{sec:reference-models}

\begin{table}[t]
\centering
\footnotesize
\setlength{\tabcolsep}{1.8pt}
\begin{tabular}{@{}lrcccc@{}}
\toprule
& & olmOCR & ODB & \multicolumn{2}{c}{pdf-parse-bench} \\
\cmidrule(l){5-6}
Model & Params & ArXiv math & academic & Tables & Formulas \\
\midrule
GroundTeX 912k & 2B & 92.1 & 90.3 & 9.04 & 9.66 \\
\midrule
LightOnOCR-2-1B & 1B & 90.8 & 87.0 & 8.78 & 9.72 \\
TeleOCR & 1.2B & 80.6 & 97.3$^\dagger$ & 9.12 & 9.66 \\
Infinity-Parser2-Pro & 35B & 87.0 & 93.4 & 9.01 & 9.72 \\
\bottomrule
\end{tabular}
\caption{\textbf{Leading open-weight models} next to the GroundTeX 912k model of \cref{tab:training-results}, scored with the same harness. $^\dagger$Reproduces errors of OmniDocBench's ground truth (see text).}
\label{tab:reference-models}
\end{table}

\Cref{tab:reference-models} compares our best model with the open-weight models that lead the overall rankings of the three benchmarks as of October 2026: \textit{Infinity-Parser2-Pro} \citep{huang2026infinityparser2}, \textit{TeleOCR} \citep{cai2026teleocr}, and \textit{LightOnOCR-2-1B} \citep{taghadouini2026lightonocr}. Each runs with its released inference settings. The GroundTeX 912k model scores highest on olmOCR-Bench ArXiv math and comes within 0.08 of the best pdf-parse-bench ratings. On OmniDocBench academic, Infinity-Parser2-Pro and TeleOCR lead.

The comparison is not controlled. The reference models draw on far larger resources: Infinity-Parser2-Pro builds on a 35B mixture-of-experts model, LightOnOCR-2 trains on 43M pages, and all three add reinforcement learning. More importantly, none of the three papers rules out benchmark pages in its training data. We check ours for them (\cref{sec:training-details}). TeleOCR even reproduces errors in OmniDocBench's ground truth. In 33 of its formulas, the column specification of an array, such as \texttt{\{ccc\}}, does not match the columns printed on the page. A model that reads the page has no reason to write this specification, yet TeleOCR writes it in 16 of the 33.

\section{Label Errors Inherited by the Models} \label{sec:inherited-details}

\begin{table}[t]
\centering
\footnotesize
\setlength{\tabcolsep}{3pt}
\begin{tabular}{@{}lrrrrrr@{}}
\toprule
& \multicolumn{2}{c}{\texttt{\textbackslash unknown}} & \multicolumn{2}{c}{\texttt{\textbackslash cite}} & \multicolumn{2}{c@{}}{Macros} \\
\cmidrule(lr){2-3} \cmidrule(lr){4-5} \cmidrule(l){6-7}
& labels & outputs & labels & outputs & labels & outputs \\
\midrule
GroundTeX & 0.0 & 0.0 & 0.8 & 0.8 & 0.2 & 0.0 \\
NVpdftex & 11.7 & 18.8 & 0.0 & 0.0 & 0.1 & 0.0 \\
Nougat & 0.0 & 0.0 & 0.5 & 0.6 & 0.4 & 0.0 \\
DocGenome & 0.0 & 0.0 & 89.1 & 90.8 & 10.2 & 21.3 \\
\midrule
Qwen3.5-2B-Base & -- & 0.0 & -- & 0.0 & -- & 0.0 \\
\bottomrule
\end{tabular}
\caption{\textbf{Label errors in model outputs.} Share of pages (\%) with each of three label errors: \texttt{\textbackslash unknown} in place of a symbol, reference commands (\texttt{\textbackslash cite}, \texttt{\textbackslash ref}, or \texttt{\textbackslash label}) in place of printed numbers, and author-defined macros in math. \emph{Labels} columns cover a pipeline's 2,000 validation labels, and \emph{outputs} columns cover what its 250k model writes on olmOCR-Bench ArXiv math. The base model without fine-tuning writes none of the three.}
\label{tab:inherited}
\end{table}

\Cref{tab:inherited} tracks three kinds of commands that appear in a pipeline's labels but never on a page. NVpdftex writes \verb|\unknown| for a symbol it cannot map to LaTeX. The commands \verb|\cite|, \verb|\ref|, and \verb|\label| carry the keys of citations and cross-references, where the page prints a number such as [12]. Author macros are shorthands that a paper defines for itself, such as \verb|\R| for $\mathbb{R}$. A model cannot read any of these off the page image, so wherever it writes one, it has learned it from its labels. We count the pages that contain each kind with regular expressions, in each pipeline's validation labels and in the raw outputs of its model. Since author macros differ from paper to paper, we count a proxy: single-capital-letter macros and common shorthands such as \verb|\eps|.

\newsavebox{\promptbox}
\begin{figure*}[t]
\centering
\makeatletter
\def\verbatim@font{\fontencoding{T1}\fontfamily{pcr}\fontsize{8}{9.5}\selectfont}
\makeatother
\begin{lrbox}{\promptbox}
\begin{minipage}{390pt}
\begin{verbatim}
You are a meticulous reviewer for a document-extraction system. You receive an
image of one document page and its claimed extraction as text with Markdown,
LaTeX, and HTML markup. Judge whether the extraction represents the visible
page content faithfully, completely, and in reading order; a float or footnote
that interrupts a paragraph may move to either end of it.

Accept:
- Notation: any Markdown, LaTeX, or HTML, each for its purpose: math notation
  for math, text markup for text.
- Optional content: running headers, footers, page numbers, emphasis, and the
  content of graphics may be included or omitted; a placeholder may stand in
  for a graphic.

Issue kinds:
- missing_content: on the page but not in the extraction.
- spurious_content: in the extraction but not on the page.
- wrong_text: garbled, truncated, wrongly merged, or wrongly split text,
  including whitespace artifacts and leftover line-break hyphens, or text
  markup (emphasis, sub/superscript) that the page does not show.
- wrong_structure: a heading, list, table, or formula marked up as something
  else.
- reading_order: the content sequence contradicts the page.
- other: anything else worth reporting.

Respond with one JSON object and nothing else:
{"analysis": "your comparison of the page and the extraction",
 "issues": [{"description": "the concrete discrepancy", "kind": "<issue kind>"}]}
Compare in analysis first, then list each discrepancy in issues; an empty
issues list means the page is faithfully represented.
\end{verbatim}
\end{minipage}
\end{lrbox}
\tikz\node[draw=black!25, fill=black!4, rounded corners=3pt, inner xsep=10pt, inner ysep=8pt, line width=0.5pt]{\usebox{\promptbox}};
\caption{\textbf{System prompt of the LLM judge} (\cref{sec:audit}).}
\label{fig:judge-prompt}
\end{figure*}

\end{document}

%% file: figures/teaser.tex
\definecolor{gtxHead}{HTML}{B23A5B}
\definecolor{gtxText}{HTML}{1F8A93}
\definecolor{gtxFormula}{HTML}{C86F1C}
\definecolor{gtxTable}{HTML}{3D8A3A}
\definecolor{gtxCaption}{HTML}{6A5BB0}
\definecolor{gtxAccent}{HTML}{2D6CB0}
\definecolor{gtxInk}{HTML}{1A1D22}
\definecolor{gtxMuted}{HTML}{5C636E}
\definecolor{gtxBar}{HTML}{C4C9D0}
\definecolor{gtxRule}{HTML}{9AA1AB}
\definecolor{gtxTint}{HTML}{F3F5F8}
\definecolor{gtxPlane}{HTML}{F1F3F6}
\definecolor{gtxHl}{HTML}{E1ECF9}
\def\gbs{\char`\\}\def\glb{\char`\{}\def\grb{\char`\}}\def\gus{\char`\_}\def\gq{\char`\"}
\def\gtxSf#1{\sffamily\fontsize{#1}{#1}\selectfont}
\def\gtxTt#1{\fontencoding{T1}\fontfamily{txtt}\fontsize{#1}{#1}\selectfont\frenchspacing}
\def\gtxRm#1{\rmfamily\fontsize{#1}{#1}\selectfont}
\def\gtxPage{%
  \filldraw[fill=white, draw=gtxRule, line width=.5bp] (0,0) rectangle (104,-100);
  \node[anchor=base west, inner sep=0pt, font=\gtxRm{8.5}\bfseries] at (7,-13) {3\enspace Method};
  \fill[gtxBar] (7,-19.5) rectangle ++(60,-2.2);
  \node[anchor=base, inner sep=0pt, font=\gtxRm{9}] at (52,-33) {$\mathcal{L}=\sum_i \ell_i$};
  \node[anchor=base east, inner sep=0pt, font=\gtxRm{6.5}] at (97,-33) {(1)};
  \node[anchor=base west, inner sep=0pt, font=\gtxRm{7}] at (7,-47.5) {\textbf{Table 1.} Results.};
  \draw[gtxInk, line width=.55bp] (7,-53.5) -- (97,-53.5) (7,-80) -- (97,-80);
  \draw[gtxInk, line width=.3bp] (7,-62.5) -- (97,-62.5);
  \begin{scope}[every node/.style={inner sep=0pt, font=\gtxRm{6.5}}]
    \node[anchor=base west] at (10,-60) {Model};
    \node[anchor=base east] at (56,-60) {P}; \node[anchor=base east] at (75,-60) {R}; \node[anchor=base east] at (94,-60) {F1};
    \node[anchor=base west] at (10,-69.5) {Ours};
    \node[anchor=base east] at (56,-69.5) {.93}; \node[anchor=base east] at (75,-69.5) {.89}; \node[anchor=base east] at (94,-69.5) {.91};
    \node[anchor=base west] at (10,-77) {Base};
    \node[anchor=base east] at (56,-77) {.86}; \node[anchor=base east] at (75,-77) {.82}; \node[anchor=base east] at (94,-77) {.84};
  \end{scope}
  \fill[gtxBar] (7,-86.5) rectangle ++(45,-2.2);
  \node[anchor=base west, inner sep=0pt, font=\gtxRm{6.5}] at (54,-88.7) {[12]};
  \fill[gtxBar] (7,-93) rectangle ++(12,-2.2);
  \node[anchor=base west, inner sep=0pt, font=\gtxRm{6.5}] at (21,-95.2) {$p$ = 0.25.};%
}
\begin{tikzpicture}[x=1bp, y=1bp,
    lbl/.style={inner sep=0pt, anchor=base},
    pill/.style={draw=#1, fill=#1, fill opacity=.16, draw opacity=1, text opacity=1,
      text=gtxInk, rounded corners=4.5bp, line width=.8bp, minimum height=9bp,
      inner xsep=3.5bp, inner ysep=0pt, text height=5bp, text depth=0pt, font=\gtxSf{7}},
    pin/.style={draw=#1, line width=1bp},
    region/.style={draw=#1, fill=#1, fill opacity=.14, draw opacity=1, line width=.5bp},
    flow/.style={draw=gtxMuted, line width=1bp, -{Stealth[length=5.5bp, width=5bp]}},
    texfile/.pic={\filldraw[fill=white, draw=gtxMuted, line width=.45bp]
      (0,0) -- (3.4,0) -- (5,-1.6) -- (5,-6.6) -- (0,-6.6) -- cycle;},
    gtxfile/.pic={\filldraw[fill=gtxHl, draw=gtxAccent, line width=.6bp]
      (0,0) -- (3.4,0) -- (5,-1.6) -- (5,-6.6) -- (0,-6.6) -- cycle;}]
  \useasboundingbox (0,0) rectangle (495,-196);

  \node[lbl, font=\gtxSf{9}\bfseries] at (62,-12) {LaTeX source};
  \node[lbl, font=\gtxSf{9}\bfseries] at (236,-12) {Tagged PDF};
  \node[lbl, font=\gtxSf{9}\bfseries] at (431,-12) {Page annotations};

  \begin{scope}[shift={(2,-22)}]
    \filldraw[fill=gtxTint, draw=gtxBar, line width=.45bp, rounded corners=2.5bp]
      (0,-171) -- (0,-15.5) -- (31,-15.5) -- (34.5,-22) -- (120,-22) -- (120,-171) -- cycle;
    \node[inner sep=0pt, anchor=base west, font=\gtxTt{5.5}, text=gtxMuted] at (4.5,-20.2) {paper.tex};
    \fill[gtxHead]    (1.5,-62.8)   rectangle (3.5,-71.45);
    \fill[gtxText]    (1.5,-71.45)  rectangle (3.5,-80.1);
    \fill[gtxFormula] (1.5,-80.1)   rectangle (3.5,-106.05);
    \fill[gtxTable]   (1.5,-106.05) rectangle (3.5,-114.7);
    \fill[gtxCaption] (1.5,-114.7)  rectangle (3.5,-123.35);
    \fill[gtxTable]   (1.5,-123.35) rectangle (3.5,-157.95);
    \fill[gtxText]    (1.5,-157.95) rectangle (3.5,-166.6);
    \begin{scope}[every node/.style={inner sep=0pt, anchor=base west, font=\gtxTt{7}}]
      \node at (7,-52.5)   {\gbs documentclass\glb article\grb};
      \node at (7,-61.15)  {...};
      \node at (7,-69.8)   {\gbs section\glb Method\grb};
      \node at (7,-78.45)  {We minimize the loss};
      \node at (7,-87.1)   {\gbs begin\glb equation\grb};
      \node at (7,-95.75)  {~\gbs mathcal\glb L\grb=\gbs sum\gus i\gbs ell\gus i};
      \node at (7,-104.4)  {\gbs end\glb equation\grb};
      \node at (7,-113.05) {\gbs begin\glb table\grb};
      \node at (7,-121.7)  {~\gbs caption\glb Results.\grb};
      \node at (7,-130.35) {~\gbs begin\glb tabular\grb\glb lccc\grb};
      \node at (7,-139)    {~~...};
      \node at (7,-147.65) {~\gbs end\glb tabular\grb};
      \node at (7,-156.3)  {\gbs end\glb table\grb};
      \node at (7,-164.95) {We train on \gbs cite\glb xu24\grb{} ...};
    \end{scope}
    \fill[black, opacity=.08, rounded corners=2.5bp] (45.5,-1.5) rectangle (121.5,-33.5);
    \filldraw[fill=gtxHl, draw=gtxAccent, line width=.6bp, rounded corners=2.5bp] (44,0) rectangle (120,-32);
    \node[lbl, anchor=base west, font=\gtxSf{6}\bfseries\itshape, text=gtxAccent] at (50,-9) {GroundTeX adds};
    \node[inner sep=0pt, anchor=base west, font=\gtxTt{7}, text=gtxAccent] at (50,-19) {\gbs DocumentMetadata\glb};
    \node[inner sep=0pt, anchor=base west, font=\gtxTt{7}, text=gtxAccent] at (50,-28) {~~tagging=on\grb};
    \fill[gtxAccent] (44,-32) circle (4.2);
    \node[inner sep=0pt, font=\gtxSf{8}\bfseries, text=white] at (44,-32) {+};
    \fill[black, opacity=.08, rounded corners=2.5bp] (71.5,-135.85) rectangle (123.5,-154.85);
    \filldraw[fill=gtxHl, draw=gtxAccent, line width=.6bp, rounded corners=2.5bp] (70,-134.35) rectangle (122,-153.35);
    \node[lbl, anchor=base west, font=\gtxSf{6}\bfseries\itshape, text=gtxAccent] at (76,-142.35) {GroundTeX};
    \node[lbl, anchor=base west, font=\gtxSf{6}\itshape, text=gtxAccent] at (76,-149.85) {wraps tabular};
    \fill[gtxAccent] (70,-143.85) circle (3.6);
    \node[inner sep=0pt, font=\gtxSf{7}\bfseries, text=white] at (70,-143.85) {+};
  \end{scope}

  \draw[flow] (126,-92) -- (170,-92);
  \node[lbl, font=\gtxSf{7}\bfseries] at (148,-87) {LuaLaTeX};
  \node[lbl, font=\gtxSf{6.5}\itshape, text=gtxMuted] at (148,-101.5) {with tagging};

  \begin{scope}[cm={1,0,-0.45,0.7,(166,-99)}, transform shape]
    \gtxPage
  \end{scope}
  \draw[pin=gtxHead]    (190,-36.8) -- (190,-106);    \fill[gtxHead]    (190,-106)    circle (1.6);
  \draw[pin=gtxText]    (202,-47.6) -- (202,-113.42); \fill[gtxText]    (202,-113.42) circle (1.6);
  \draw[pin=gtxFormula] (214,-58.4) -- (214,-120);    \fill[gtxFormula] (214,-120)    circle (1.6);
  \draw[pin=gtxCaption] (226,-69.2) -- (226,-130.5);  \fill[gtxCaption] (226,-130.5)  circle (1.6);
  \draw[pin=gtxTable]   (238,-80)   -- (238,-144.5);  \fill[gtxTable]   (238,-144.5)  circle (1.6);
  \draw[pin=gtxText]    (250,-90.8) -- (250,-160.32); \fill[gtxText]    (250,-160.32) circle (1.6);
  \begin{scope}[cm={1,0,-0.45,0.7,(166,-26)}]
    \filldraw[fill=gtxPlane, fill opacity=.72, draw=gtxRule, draw opacity=1, line width=.6bp] (0,0) rectangle (104,-100);
  \end{scope}
  \draw[gtxMuted, line width=.75bp] (266,-26) -- (304.77,-86.3);
  \node[pill=gtxHead,    anchor=west] (nH)  at (184,-32.3) {Heading};
  \node[pill=gtxText,    anchor=west] (nP)  at (196,-43.1) {Paragraph};
  \node[pill=gtxFormula, anchor=west] (nF)  at (208,-53.9) {Formula};
  \node[pill=gtxCaption, anchor=west] (nC)  at (220,-64.7) {Caption};
  \node[pill=gtxTable,   anchor=west] (nT)  at (232,-75.5) {Table};
  \node[pill=gtxText,    anchor=west] (nP2) at (244,-86.3) {Paragraph};
  \pic at ([shift={(2,3.3)}]nF.east) {texfile};
  \pic at ([shift={(2,3.3)}]nT.east) {gtxfile};
  \begin{scope}[gtxMuted, line width=.6bp]
    \draw (nH.east) -- (270.05,-32.3);
    \draw (nP.east) -- (276.99,-43.1);
    \draw ([xshift=7.5bp]nF.east) -- (283.94,-53.9);
    \draw (nC.east) -- (290.88,-64.7);
    \draw ([xshift=7.5bp]nT.east) -- (297.82,-75.5);
    \draw (nP2.east) -- (304.77,-86.3);
  \end{scope}
  \fill[gtxMuted, rounded corners=1.5bp] (225,-26.3) rectangle (270,-18.6);
  \node[inner sep=0pt, font=\gtxSf{6}\bfseries, text=white] at (247.5,-22.6) {structure tree};
  \fill[gtxMuted, rounded corners=1.5bp] (211,-168.7) rectangle (253,-176.4);
  \node[inner sep=0pt, font=\gtxSf{6}\bfseries, text=white] at (232,-172.7) {page content};
  \node[lbl, anchor=base east, font=\gtxSf{6.5}\itshape, text=gtxMuted] at (180.5,-70.5) {links (MCIDs)};
  \draw[gtxMuted, line width=.45bp] (182,-68) -- (190,-68); \fill[gtxMuted] (190,-68) circle (1);
  \node[lbl, anchor=base west, font=\gtxSf{6.5}, text=gtxMuted] at (157.6,-190.5) {LaTeX source attached};
  \pic at (229.8,-183.7) {texfile};
  \node[lbl, anchor=base west, font=\gtxSf{6.5}, text=gtxMuted] at (237.8,-190.5) {natively};
  \pic at (269.6,-183.7) {gtxfile};
  \node[lbl, anchor=base west, font=\gtxSf{6.5}, text=gtxAccent] at (277.6,-190.5) {via GroundTeX};

  \draw[flow] (320,-92) -- (362,-92);
  \node[lbl, font=\gtxSf{7}\bfseries] at (341,-87) {GroundTeX};
  \node[lbl, font=\gtxSf{6.5}\itshape, text=gtxMuted] at (341,-101.5) {extraction};

  \begin{scope}[shift={(379,-22)}]
    \gtxPage
    \filldraw[region=gtxHead]    (6,-5)    rectangle ++(44,-10);
    \filldraw[region=gtxText]    (6,-17.5) rectangle ++(63,-6);
    \filldraw[region=gtxFormula] (31,-25)  rectangle ++(42,-11);
    \filldraw[region=gtxCaption] (6,-41)   rectangle ++(62,-9);
    \filldraw[region=gtxTable]   (6,-51.5) rectangle ++(92,-30.5);
    \filldraw[region=gtxText]    (6,-84)   rectangle ++(60,-13);
    \foreach \col/\y/\x/\n in {gtxHead/8.5/2.5/1, gtxText/20.5/2.5/2, gtxFormula/28.5/27.5/3,
        gtxCaption/44.5/2.5/4, gtxTable/55/2.5/5, gtxText/87.5/2.5/6} {
      \fill[\col] (\x,-\y) circle (3.6);
      \node[inner sep=0pt, font=\gtxSf{6}\bfseries, text=white] at (\x,-\y) {\n};
    }
  \end{scope}
  \filldraw[fill=white, draw=gtxRule, line width=.6bp, rounded corners=2.5bp] (365,-126) rectangle (494,-195.5);
  \fill[gtxFormula, opacity=.12] (366,-144.5) rectangle (493,-169.5);
  \begin{scope}[every node/.style={inner sep=0pt, anchor=base west, font=\gtxTt{6}}]
    \node at (369,-135) {[\glb\gq label\gq:{\color{gtxHead}\gq section\gus header\gq},...\grb,};
    \node at (369,-143) {~\glb\gq label\gq:{\color{gtxText}\gq text\gq},...\grb,};
    \node at (369,-151) {~\glb\gq label\gq:{\color{gtxFormula}\gq formula\gq},};
    \node at (369,-159) {~~\gq bbox\gq:[212,322,402,351],};
    \node at (369,-167) {~~\gq latex\gq:\gq\gbs mathcal\glb L\grb=\gbs sum\gus i\gbs ell\gus i\gq\grb,};
    \node at (369,-175) {~\glb\gq label\gq:{\color{gtxCaption}\gq caption\gq},...\grb,};
    \node at (369,-183) {~\glb\gq label\gq:{\color{gtxTable}\gq table\gq},...\grb,};
    \node at (369,-191) {~\glb\gq label\gq:{\color{gtxText}\gq text\gq},...\grb]};
  \end{scope}
  \foreach \col/\y/\n in {gtxHead/132.8/1, gtxText/140.8/2, gtxFormula/148.8/3, gtxCaption/172.8/4,
      gtxTable/180.8/5, gtxText/188.8/6} {
    \fill[\col] (365,-\y) circle (3.4);
    \node[inner sep=0pt, font=\gtxSf{6}\bfseries, text=white] at (365,-\y) {\n};
  }
\end{tikzpicture}%

%% file: figures/pipeline-comparison.tex
\definecolor{gtxHead}{HTML}{B23A5B}
\definecolor{gtxText}{HTML}{1F8A93}
\definecolor{gtxFormula}{HTML}{C86F1C}
\definecolor{gtxTable}{HTML}{3D8A3A}
\definecolor{gtxCaption}{HTML}{6A5BB0}
\definecolor{gtxAccent}{HTML}{2D6CB0}
\definecolor{gtxInk}{HTML}{1A1D22}
\definecolor{gtxMuted}{HTML}{5C636E}
\definecolor{gtxBar}{HTML}{C4C9D0}
\definecolor{gtxRule}{HTML}{9AA1AB}
\definecolor{gtxTint}{HTML}{F3F5F8}
\definecolor{gtxHl}{HTML}{E1ECF9}
\definecolor{gtxColBg}{HTML}{EEF4FC}
\definecolor{gtxSep}{HTML}{E3E6EA}
\definecolor{gtxGhost}{HTML}{EDEFF2}
\definecolor{gtxGhostTxt}{HTML}{E3E6EA}
\definecolor{gtxDark}{HTML}{3A3F47}
\definecolor{gtxFlag}{HTML}{C8372D}
\definecolor{gtxPanel}{HTML}{F3F4F6}
\colorlet{gtxHead}{gtxRule}\colorlet{gtxFormula}{gtxRule}\colorlet{gtxCaption}{gtxRule}
\colorlet{gtxTable}{gtxRule}\colorlet{gtxText}{gtxMuted}
\def\gbs{\char`\\}\def\glb{\char`\{}\def\grb{\char`\}}
\def\gtxSf#1{\sffamily\fontsize{#1}{#1}\selectfont}
\def\gtxSfL#1#2{\sffamily\fontsize{#1}{#2}\selectfont}
\def\gtxTt#1{\fontencoding{T1}\fontfamily{txtt}\fontsize{#1}{#1}\selectfont\frenchspacing}
\def\gtxRm#1{\rmfamily\fontsize{#1}{#1}\selectfont}
\def\gtxFlagged#1{\textcolor{gtxFlag}{#1}}
\def\gtxUS{\makebox[.525em][c]{\rule[-.056em]{.42em}{.10em}}}
\def\gtxSecNo#1{{\mdseries\color{gtxMuted}\ref*{#1}}\ }
\def\gtxCmpPage#1#2#3#4#5#6#7#8#9{%
  \filldraw[fill=white, draw=gtxRule, line width=.58bp] (40,4) rectangle ++(34,46);
  \fill[#1] (44,7) rectangle ++(15,2.4);
  \fill[#4] (44,12.8) rectangle ++(17,1.4);
  \node[anchor=base, inner sep=0pt, font=\gtxRm{5.8}, text=#2] at (55.5,20.6) {$\mathcal{L}{=}\sum\ell$};
  \node[anchor=base east, inner sep=0pt, font=\gtxRm{3.94}, text=#2] at (71,20.6) {(1)};
  \fill[#3] (44,23.6) rectangle ++(6,1.4);
  \fill[#4] (51,23.6) rectangle ++(10,1.4);
  \draw[#5, line width=.64bp] (44,27) -- (70,27) (44,38) -- (70,38);
  \draw[#5, line width=.35bp] (44,30) -- (70,30);
  \foreach \cx/\cw in {45/6,55/3.5,60/3.5,65.5/3.5} {%
    \fill[#6] (\cx,28.2) rectangle ++(\cw,1.1);
    \fill[#7] (\cx,31.8) rectangle ++(\cw,1.1) (\cx,34.9) rectangle ++(\cw,1.1);
  }%
  \fill[#8] (44,42.4) rectangle ++(18,1.4) (44,45.3) rectangle ++(4.5,1.4);
  \node[anchor=base west, inner sep=0pt, font=\gtxRm{4.17}, text=#9] at (63.2,43.9) {[12]};
  \node[anchor=base west, inner sep=0pt, font=\gtxRm{4.17}, text=#9] at (49.6,46.8) {$p$ = 0.25.};%
}
\def\gtxCmpPageNeutral{\gtxCmpPage{gtxInk}{gtxInk}{gtxInk}{gtxBar}{gtxInk}{gtxRule}{gtxBar}{gtxBar}{gtxInk}}
\def\gtxCmpBreak#1#2#3{%
  \begin{scope}
    \clip (38,1) rectangle (76,31);
    \begin{scope}[shift={(0,-20)}]
      #1
    \end{scope}
  \end{scope}
  \fill[white, path fading=south] (38,.6) rectangle (76,9);
  \path[fill=white] (40,56) -- (40,34) -- (52,34) -- (54,37.4) -- (74,37.4) -- (74,56) -- cycle;
  \draw[gtxRule, line width=.58bp] (40,56) -- (40,34) -- (52,34) -- (54,37.4) -- (74,37.4) -- (74,56);
  \node[anchor=base west, inner sep=0pt, font=\gtxTt{3.8}, text=gtxMuted] at (41.4,36.5) {page 5};
  \fill[#2] (44,40.4) rectangle ++(21,1.4);
  \fill[#3] (44,43.6) rectangle ++(26,1.4) (44,46.5) rectangle ++(26,1.4) (44,49.4) rectangle ++(26,1.4)
    (44,52.3) rectangle ++(26,1.4);
  \fill[white, path fading=north] (38,57) rectangle (76,48);%
}
\def\gtxPageEnd#1#2#3#4#5#6{%
  \path[#5, draw=none, fill=white] (#1,#3) rectangle (#2,#4);
  \draw[#5] (#1,#3) -- (#1,#4) -- (#2,#4) -- (#2,#3);
  \fill[#6, path fading=south] (#1-1,#3+.3) rectangle (#2+1,#3-5.5);%
}
\def\gtxPageStart#1#2#3#4#5#6#7#8{%
  \path[#5, draw=none, fill=white]
    (#1,#4) -- (#1,#3) -- (#1+#8,#3) -- (#1+#8+3,#3-5.5) -- (#2,#3-5.5) -- (#2,#4) -- cycle;
  \draw[#5] (#1,#4) -- (#1,#3) -- (#1+#8,#3) -- (#1+#8+3,#3-5.5) -- (#2,#3-5.5) -- (#2,#4);
  \fill[#6, path fading=north] (#1-1,#4-.3) rectangle (#2+1,#4+5.5);
  \node[anchor=base west, inner sep=0pt, font=\gtxTt{4.6}, text=gtxMuted] at (#1+3.5,#3-4) {#7};%
}
\def\gtxVerdict#1#2#3#4{%
  \ifnum#3=1
    \draw[gtxAccent, line width=.9bp, line cap=round, line join=round] (#1+4,#2+1.9) -- (#1+5.5,#2+.2) -- (#1+8.2,#2+4.1);
    \node[anchor=base west, inner sep=0pt, font=\gtxSf{6}\bfseries, text=gtxAccent] at (#1+10.5,#2) {#4};
  \else
    \draw[gtxFlag, line width=.9bp, line cap=round] (#1+4.3,#2+.3) -- ++(3.4,3.4) (#1+4.3,#2+3.7) -- ++(3.4,-3.4);
    \node[anchor=base west, inner sep=0pt, font=\gtxSf{6}\bfseries, text=gtxFlag] at (#1+10.5,#2) {#4};
  \fi}
\begin{tikzpicture}[x=1bp, y=1bp,
    lbl/.style={inner sep=0pt, anchor=base west},
    head/.style={inner sep=0pt, anchor=north west, text width=95.5bp, align=left,
      execute at begin node={\hyphenpenalty=10000\exhyphenpenalty=10000}},
    chip/.style={draw=#1, line width=.5bp, rounded corners=2.5bp},
    sheet/.style={draw=gtxRule, line width=.5bp},
    flow/.style={draw=gtxMuted, line width=.8bp, -{Stealth[length=4bp, width=3.6bp]}},
    picto/.style={x=1.2434bp, y=-1.2434bp}]
  \useasboundingbox (0,0) rectangle (495,-200.5);

  \filldraw[fill=gtxColBg, draw=gtxAccent, line width=.5bp, rounded corners=3bp] (393,-1) rectangle (495,-199.5);
  \fill[gtxPanel, rounded corners=3bp] (0,-1) rectangle (64,-199.5);
  \begin{scope}[draw=gtxSep, line width=.6bp, rounded corners=3bp]
    \draw (66.5,-1) rectangle (167.5,-199.5);
    \draw (175.5,-1) rectangle (276.5,-199.5);
    \draw (284.5,-1) rectangle (385.5,-199.5);
  \end{scope}

  \node[head, font=\gtxSfL{7.5}{9}\bfseries] at (69,-4) {\gtxSecNo{sec:nougat}Post-hoc\\alignment};
  \node[head, font=\gtxSfL{7.5}{9}\bfseries] at (178,-4) {\gtxSecNo{sec:docgenome}Color-coded\\recompilation};
  \node[head, font=\gtxSfL{7.5}{9}\bfseries] at (287,-4) {\gtxSecNo{sec:nvpdftex}Annotation during\\compilation};
  \node[head, font=\gtxSfL{7.5}{9}\bfseries, text=gtxAccent] at (396,-4) {\gtxSecNo{sec:groundtex}Ground truth\\from tagging};
  \begin{scope}[every node/.style={head, font=\gtxSfL{6.5}{8}\itshape, text=gtxMuted}]
    \node at (69,-23) {Nougat pipeline};
    \node at (178,-23) {DocGenome, LaTeX Rainbow};
    \node at (287,-23) {NVpdftex};
    \node[text=gtxAccent] at (396,-23) {GroundTeX};
  \end{scope}
  \begin{scope}[every node/.style={head, font=\gtxSfL{6.5}{8}}]
    \node at (69,-33) {a Markdown conversion is matched to the PDF text};
    \node at (178,-33) {each source unit is rendered alone to find its box};
    \node at (287,-33) {TeX typesets; text is read back from the glyphs};
    \node at (396,-33) {LaTeX tags link each element to its content};
  \end{scope}

  \filldraw[fill=white, draw=gtxBar, line width=.5bp, rounded corners=2bp]
    (2,-51) -- (2,-4) -- (32,-4) -- (35,-10.5) -- (62,-10.5) -- (62,-51) -- cycle;
  \node[lbl, font=\gtxTt{5}, text=gtxMuted] at (5.5,-8.6) {paper.tex};
  \begin{scope}[every node/.style={lbl, font=\gtxTt{6}}]
    \node at (6,-20) {We train on};
    \node at (6,-28.5) {\gbs cite\glb xu24\grb{} with};
    \node at (6,-37) {\$p=0.25\$.};
    \node at (6,-45.5) {Then we fine-tune};
  \end{scope}
  \draw[flow] (32,-54) -- (32,-130);
  \node[lbl, font=\gtxSf{5.5}, text=gtxMuted] at (36,-96) {compile};

  \begin{scope}[shift={(69.75,-54)}, picto]
    \filldraw[fill=gtxTint, draw=gtxBar, line width=.52bp, rounded corners=1.2bp]
      (2,57) -- (2,.6) -- (12,.6) -- (14,4) -- (34,4) -- (34,57);
    \node[lbl, font=\gtxTt{3.8}, text=gtxMuted] at (3.4,3.1) {.md};
    \path[fill=white] (3,5.2) -- (3,32.5) -- (8.25,32.5) -- (8.25,26.5) -- (33,26.5) -- (33,5.2) -- cycle
      (3,57) -- (3,33.7) -- (9.05,33.7) -- (9.05,27.7) -- (33,27.7) -- (33,57) -- cycle;
    \draw[gtxRule, line width=.58bp] (3,5.2) -- (3,32.5) (33,26.5) -- (33,5.2) (3,33.7) -- (3,57)
      (33,27.7) -- (33,57);
    \draw[gtxFlag, line width=.7bp, line join=round] (3,32.5) -- (8.25,32.5) -- (8.25,26.5) -- (33,26.5)
      (3,33.7) -- (9.05,33.7) -- (9.05,27.7) -- (33,27.7);
    \fill[gtxRule] (4.3,7) rectangle ++(5,1.2);
    \fill[gtxBar] (10.3,7) rectangle ++(13,1.2) (4.3,10.6) rectangle ++(26,1.2) (4.3,13.2) rectangle ++(26,1.2)
      (4.3,15.8) rectangle ++(26,1.2) (4.3,19.6) rectangle ++(26,1.2) (4.3,41) rectangle ++(26,1.2)
      (4.3,43.6) rectangle ++(26,1.2) (4.3,46.2) rectangle ++(14,1.2) (4.3,50.2) rectangle ++(26,1.2)
      (4.3,52.8) rectangle ++(26,1.2);
    \begin{scope}[every node/.style={lbl, font=\gtxTt{4.17}}]
      \node at (4.3,25) {We train on [12]};
      \node at (4.3,31) {wi};
      \node at (9.5,31) {\gtxFlagged{th \$p=0.25\$.}};
      \node at (4.3,37) {Then we ...};
    \end{scope}
    \fill[gtxTint, path fading=south] (2.6,4.4) rectangle (33.4,9.6);
    \fill[white, path fading=north] (1,57.5) rectangle (35,50);
    \gtxCmpBreak{\gtxCmpPageNeutral}{gtxBar}{gtxBar}
    \draw[gtxFlag, line width=.7bp] (46.3,23.8) -- (46.3,28.4);
    \draw[gtxMuted, line width=.46bp, dash pattern=on 1.16bp off .93bp] (33.4,26.5) -- (39.6,30.2)
      (33.4,27.7) -- (39.6,34.2);
  \end{scope}

  \begin{scope}[shift={(178.75,-54)}, picto]
    \filldraw[fill=gtxTint, draw=gtxBar, line width=.52bp, rounded corners=1.2bp]
      (2,50) -- (2,.6) -- (13.5,.6) -- (15.5,4) -- (32,4) -- (32,50) -- cycle;
    \node[lbl, font=\gtxTt{3.8}, text=gtxMuted] at (3.4,3.1) {.tex};
    \begin{scope}[every node/.style={lbl, font=\gtxTt{4.17}}]
      \node[text=gtxRule] at (4.2,10) {\glb\gbs color\glb white\grb};
      \fill[gtxBar!70!white] (6.4,12) rectangle ++(21,1.1) (6.4,14.4) rectangle ++(13,1.1);
      \node[text=gtxRule] at (20.4,15.5) {\grb};
      \node[text=gtxInk] at (4.2,20.6) {\glb\gbs color\glb black\grb};
      \fill[gtxDark] (6.4,22.6) rectangle ++(17,1.2);
      \node at (6.4,28.2) {\gbs cite\glb xu24\grb};
      \node at (6.4,32.8) {\$p=0.25\$.};
      \fill[gtxDark] (6.4,35.4) rectangle ++(14,1.2);
      \node at (21.4,36.5) {\grb};
      \node[text=gtxRule] at (4.2,42.4) {\glb\gbs color\glb white\grb};
      \fill[gtxBar!70!white] (6.4,44.4) rectangle ++(21,1.1) (6.4,46.8) rectangle ++(9,1.1);
      \node[text=gtxRule] at (16.4,47.9) {\grb};
    \end{scope}
    \draw[gtxDark, line width=.6bp] (3.9,17.6) -- (3.3,17.6) -- (3.3,37.6) -- (3.9,37.6);
    \gtxCmpBreak{\gtxCmpPage{gtxGhost}{gtxGhostTxt}{gtxGhost}{gtxGhost}{gtxGhost}{gtxGhost}{gtxGhost}{gtxDark}{gtxInk}}%
      {gtxDark}{gtxGhost}
    \draw[gtxText, line width=.69bp] (43,21.4) rectangle (71,27.9) (43,39.2) rectangle (66.5,43)
      (32.4,27.4) -- (42.6,24.6) (32.4,27.4) -- (42.6,41.1);
    \fill[gtxText] (32.4,27.4) circle[radius=1.04bp] (42.6,24.6) circle[radius=1.04bp]
      (42.6,41.1) circle[radius=1.04bp];
  \end{scope}

  \begin{scope}[shift={(287.75,-54)}, picto]
    \filldraw[fill=gtxTint, draw=gtxBar, line width=.52bp, rounded corners=1.2bp]
      (3,16) -- (3,3.4) -- (13,3.4) -- (15,7) -- (30,7) -- (30,16) -- cycle;
    \node[lbl, font=\gtxTt{3.8}, text=gtxMuted] at (4.4,5.9) {.tex};
    \node[inner sep=0pt, anchor=base, font=\gtxTt{5.33}] at (16.5,13) {\$p=0.25\$};
    \draw[gtxMuted, line width=.81bp] (30.8,11.5) -- (36.8,11.5);
    \fill[gtxMuted] (36.6,10) -- (39.4,11.5) -- (36.6,13) -- cycle;
    \node[inner sep=0pt, anchor=base, font=\gtxSf{4.17}\bfseries] at (35.1,9.2) {TeX};
    \gtxCmpPageNeutral
    \draw[gtxFlag, line width=.58bp, rounded corners=.93bp] (48.8,43.9) rectangle ++(15.4,4);
    \draw[gtxMuted, line width=.81bp, rounded corners=1.2bp] (34.6,11.5) -- (34.6,45.9) -- (33.4,45.9);
    \fill[gtxMuted] (33.6,44.4) -- (30.8,45.9) -- (33.6,47.4) -- cycle;
    \filldraw[fill=white, draw=gtxText, line width=.58bp, rounded corners=1.39bp] (3,41.4) rectangle ++(27,9);
    \node[inner sep=0pt, anchor=base, font=\gtxTt{4.86}] at (16.5,47.4)
      {\gtxFlagged{\gtxUS p\gtxUS=0\gtxUS.\gtxUS 25}};
    \node[inner sep=0pt, anchor=base, font=\gtxSf{4.17}, text=gtxMuted] at (16.5,54.8) {label from glyphs};
  \end{scope}

  \begin{scope}[shift={(396.75,-54)}, picto]
    \colorlet{gtxHead}{gtxAccent}\colorlet{gtxFormula}{gtxAccent}\colorlet{gtxCaption}{gtxAccent}
    \colorlet{gtxTable}{gtxAccent}\colorlet{gtxText}{gtxAccent}
    \node[lbl, font=\gtxSf{5.33}\bfseries, text=gtxMuted] at (2,4.6) {structure tree};
    \draw[gtxMuted, line width=.58bp] (4.5,6.2) -- (4.5,43.1);
    \foreach \y in {8.2,13.5,18.9,24.3,32.5,43.1} {\draw[gtxMuted, line width=.58bp] (4.5,\y) -- (8,\y);}
    \gtxCmpPageNeutral
    \draw[gtxHead, line width=.81bp] (27,8.2) -- (45,8.2);
    \draw[gtxText, line width=.81bp] (27,13.5) -- (45,13.5);
    \draw[gtxFormula, line width=.81bp] (32.6,18.9) -- (52.4,18.9);
    \draw[gtxCaption, line width=.81bp] (27,24.3) -- (45,24.3);
    \draw[gtxTable, line width=.81bp] (32.6,32.5) -- (45,32.5);
    \draw[gtxText, line width=.81bp] (27,43.1) -- (45,43.1);
    \fill[gtxHead] (45,8.2) circle[radius=1.27bp];
    \fill[gtxText] (45,13.5) circle[radius=1.27bp];
    \fill[gtxFormula] (52.4,18.9) circle[radius=1.27bp];
    \fill[gtxCaption] (45,24.3) circle[radius=1.27bp];
    \fill[gtxTable] (45,32.5) circle[radius=1.27bp];
    \fill[gtxText] (45,43.1) circle[radius=1.27bp];
    \foreach \c/\y in {gtxHead/8.2, gtxText/13.5, gtxFormula/18.9, gtxCaption/24.3, gtxTable/32.5, gtxText/43.1} {%
      \filldraw[fill=\c, fill opacity=.16, draw=\c, line width=.64bp, rounded corners=2.45bp] (8,\y-2.1) rectangle ++(19,4.2);
    }
    \begin{scope}[every node/.style={inner sep=0pt, anchor=base, font=\gtxSf{3.7}}]
      \node at (17.5,9.35) {Heading};
      \node at (17.5,14.65) {Paragraph};
      \node at (17.5,20.05) {Formula};
      \node at (17.5,25.45) {Caption};
      \node at (17.5,33.65) {Table};
      \node at (17.5,44.25) {Paragraph};
    \end{scope}
    \filldraw[fill=white, draw=gtxMuted, line width=.46bp] (28.6,16.6) -- (31,16.6) -- (32,17.6) -- (32,21.2) -- (28.6,21.2) -- cycle;
    \filldraw[fill=gtxHl, draw=gtxAccent, line width=.58bp] (28.6,30.2) -- (31,30.2) -- (32,31.2) -- (32,34.8) -- (28.6,34.8) -- cycle;
  \end{scope}

  \draw[gtxSep, line width=.5bp] (0,-129) -- (66,-129);
  \draw[gtxRule, line width=.6bp] (66,-132) -- (66,-129) -- (495,-129) -- (495,-132);
  \node[fill=white, inner xsep=3bp, inner ysep=1.5bp, font=\gtxSf{6}\bfseries, text=gtxMuted]
    at (280.5,-129) {Resulting annotations};

  \foreach \x in {117,226,335} {\draw[flow] (\x,-124.5) -- (\x,-132.5);}
  \draw[flow, draw=gtxAccent] (444,-124.5) -- (444,-132.5);

  \gtxPageEnd{2}{62}{-133.5}{-157.5}{sheet}{gtxPanel}
  \gtxPageStart{2}{62}{-161.5}{-181.5}{sheet}{gtxPanel}{page 5}{22}
  \node[lbl, font=\gtxRm{7}] at (6,-144) {We train on [12]};
  \node[lbl, font=\gtxRm{7}] at (6,-152) {with $p$ = 0.25.};
  \node[lbl, font=\gtxRm{7}, text=gtxRule] at (6,-174.5) {Then we \dots};

  \gtxPageEnd{69}{165}{-133.5}{-157.5}{chip=gtxText}{white}
  \gtxPageStart{69}{165}{-161.5}{-181.5}{chip=gtxText}{white}{annotation, page 5}{53}
  \node[lbl, font=\gtxTt{6.25}] at (73,-144) {We train on [12]};
  \node[lbl, font=\gtxTt{6.25}] at (73,-152) {wi};
  \node[lbl, font=\gtxTt{6.25}] at (73,-174.5) {\gtxFlagged{th \$p=0.25\$.} \textcolor{gtxRule}{Then we \dots}};

  \gtxPageEnd{178}{274}{-133.5}{-165.5}{chip=gtxText}{white}
  \gtxPageStart{178}{274}{-169.5}{-189.5}{chip=gtxText}{white}{annotation, page 5}{53}
  \node[lbl, font=\gtxTt{6.25}] at (182,-144) {We train on \gtxFlagged{\gbs cite\glb xu24\grb}};
  \node[lbl, font=\gtxTt{6.25}] at (182,-152) {with \$p=0.25\$.};
  \node[lbl, font=\gtxTt{6.25}, text=gtxFlag] at (182,-160) {Then we fine-tune};
  \node[lbl, font=\gtxTt{6.25}, text=gtxFlag] at (182,-182.5) {We train on \gbs cite\glb xu24\grb};

  \gtxPageEnd{287}{383}{-133.5}{-157.5}{chip=gtxText}{white}
  \gtxPageStart{287}{383}{-161.5}{-181.5}{chip=gtxText}{white}{annotation, page 5}{53}
  \node[lbl, font=\gtxTt{6.25}] at (291,-144) {We train on [12]};
  \node[lbl, font=\gtxTt{6.25}] at (291,-152)
    {with \gtxFlagged{\gtxUS p\gtxUS=0\gtxUS.\gtxUS 25}.};
  \node[lbl, font=\gtxTt{6.25}, text=gtxRule] at (291,-174.5) {Then we \dots};

  \gtxPageEnd{396}{492}{-133.5}{-157.5}{chip=gtxAccent}{gtxColBg}
  \gtxPageStart{396}{492}{-161.5}{-181.5}{chip=gtxAccent}{gtxColBg}{annotation, page 5}{53}
  \node[lbl, font=\gtxTt{6.25}] at (400,-144) {We train on [12]};
  \node[lbl, font=\gtxTt{6.25}] at (400,-152) {with \$p=0.25\$.};
  \node[lbl, font=\gtxTt{6.25}, text=gtxRule] at (400,-174.5) {Then we \dots};
  \gtxVerdict{69}{-197}{0}{split in the wrong place}
  \gtxVerdict{178}{-197}{0}{repeated, not split}
  \gtxVerdict{287}{-197}{0}{math read as emphasis}
  \gtxVerdict{396}{-197}{1}{matches the page}
\end{tikzpicture}

%% file: figures/reading-order.tex
\definecolor{gtxHead}{HTML}{B23A5B}
\definecolor{gtxText}{HTML}{1F8A93}
\definecolor{gtxNote}{HTML}{8B7A2B}
\definecolor{gtxTable}{HTML}{3D8A3A}
\definecolor{gtxCaption}{HTML}{6A5BB0}
\definecolor{gtxInk}{HTML}{1A1D22}
\definecolor{gtxMuted}{HTML}{5C636E}
\definecolor{gtxBar}{HTML}{C4C9D0}
\definecolor{gtxRule}{HTML}{9AA1AB}
\definecolor{gtxFloat}{HTML}{8A919B}
\definecolor{gtxTint}{HTML}{F3F5F8}
\def\gtxSf#1{\sffamily\fontsize{#1}{#1}\selectfont}
\def\gtxTt#1{\fontencoding{T1}\fontfamily{txtt}\fontsize{#1}{#1}\selectfont\frenchspacing}
\def\gtxRm#1{\rmfamily\fontsize{#1}{#1}\selectfont}
\def\gtxElem#1#2#3#4#5{%
  \filldraw[draw=#1, fill=#1, fill opacity=.14, draw opacity=1, line width=.75bp,
    rounded corners=5bp] (#2,-#3+5) rectangle ++(#4,-10);
  \node[lbl, font=\gtxSf{6}, text=gtxInk] at (#2+4,-#3-2.1) {{#5}};}
\def\gtxBox#1#2#3#4{%
  \filldraw[draw=#1, fill=#1, fill opacity=.12, draw opacity=1, line width=.6bp,
    rounded corners=1bp] (104,-#2) rectangle (#4,-#3);}
\def\gtxBadge#1#2#3{%
  \fill[#1] (104,-#2) circle (3.8);
  \node[inner sep=0pt, anchor=base, font=\gtxSf{5.25}\bfseries, text=white] at (104,-#2-1.9) {#3};}
\def\gtxMcid#1#2#3{%
  \node[inner sep=1bp, anchor=east, fill=white, rounded corners=.8bp,
    font=\gtxTt{4.9}, text=gtxMuted] at (#1,-#2) {MCID #3};}
\def\gtxLine#1#2#3{\fill[gtxBar] (#1,-#2+.9) rectangle ++(#3,-1.8);}
\def\gtxSheet#1#2#3{%
  \filldraw[fill=white, draw=gtxRule, line width=.5bp]
    (94,-#2) -- (94,-#1) -- (114,-#1) -- (117,-#1-5.5) -- (236,-#1-5.5) -- (236,-#2) -- cycle;
  \node[inner sep=0pt, anchor=base west, font=\gtxTt{4.6}, text=gtxMuted] at (97.5,-#1-4) {#3};}
\begin{tikzpicture}[x=1bp, y=1bp,
    lbl/.style={inner sep=0pt, anchor=base west},
    hd/.style={inner sep=0pt, font=\gtxSf{7}\bfseries},
    sub/.style={inner sep=0pt, font=\gtxSf{6}\itshape, text=gtxMuted},
    link/.style={draw=#1, line width=.7bp}]
  \useasboundingbox (0,0) rectangle (236,-150);

  \node[hd, anchor=north west] at (0,0) {Structure tree};
  \node[sub, anchor=north west] at (0,-9) {logical order};
  \node[hd, anchor=north west] at (92,0) {Blocks on the pages};
  \node[sub, anchor=north west] at (92,-9) {numbered by first MCID};

  \gtxSheet{19}{75}{page 6}
  \gtxBox{gtxHead}{31}{39}{150}
  \node[lbl, font=\gtxRm{6.5}\bfseries, text=gtxInk] at (109,-37.3) {4.2\enspace Ablations};
  \gtxMcid{176}{35}{0\textendash 1}
  \gtxBox{gtxText}{42}{63}{230}
  \gtxLine{109}{46}{116}\gtxLine{109}{50.5}{116}\gtxLine{109}{55}{116}\gtxLine{109}{59.5}{116}
  \gtxMcid{228}{52.5}{2\textendash 57}
  \draw[gtxRule, line width=.4bp] (104,-66) -- ++(26,0);
  \gtxBox{gtxNote}{67.5}{73}{200}
  \gtxLine{109}{70.25}{86}
  \gtxMcid{198}{70.25}{58\textendash 63}

  \gtxSheet{80}{150}{page 7}
  \gtxBox{gtxCaption}{88}{95}{196}
  \node[lbl, font=\gtxRm{5.5}, text=gtxInk] at (109,-93.5) {\textbf{Table 2.} Ablations.};
  \gtxMcid{194}{91.5}{0\textendash 6}
  \gtxBox{gtxTable}{97}{117}{230}
  \begin{scope}[gtxInk]
    \draw[line width=.5bp] (109,-99.5) -- (225,-99.5) (109,-114.5) -- (225,-114.5);
    \draw[line width=.3bp] (109,-104.5) -- (225,-104.5);
  \end{scope}
  \foreach \y in {102,107.5,112} {\gtxLine{109}{\y}{20}\gtxLine{150}{\y}{14}\gtxLine{176}{\y}{14}}
  \gtxMcid{228}{108}{7\textendash 42}
  \gtxBox{gtxText}{120}{129}{230}
  \gtxLine{109}{122.5}{116}\gtxLine{109}{126.75}{62}
  \gtxMcid{228}{124.5}{43\textendash 61}
  \gtxBox{gtxText}{132}{150}{230}
  \gtxLine{116}{135}{109}\gtxLine{109}{139.5}{116}\gtxLine{109}{144}{116}\gtxLine{109}{148.5}{116}
  \gtxMcid{228}{141}{62\textendash 118}
  \fill[white, path fading=north] (93,-139) rectangle (237,-151);

  \draw[gtxRule, line width=.6bp]
    (2,-26) -- (2,-140) (2,-35) -- (6,-35) (2,-51) -- (6,-51)
    (2,-84) -- (6,-84) (2,-140) -- (6,-140)
    (10,-56) -- (10,-69) -- (14,-69)
    (10,-89) -- (10,-110) -- (14,-110) (10,-97) -- (14,-97);

  \draw[link=gtxHead]    (60,-35)  -- (100.2,-35);
  \draw[link=gtxText]    (60,-51)  .. controls (80,-51)  and (80,-52.5)  .. (100.2,-52.5);
  \draw[link=gtxText]    (60,-51)  .. controls (82,-51)  and (78,-124.5) .. (100.2,-124.5);
  \draw[link=gtxNote]    (60,-69)  .. controls (80,-69)  and (80,-70.25) .. (100.2,-70.25);
  \draw[link=gtxCaption] (60,-97)  .. controls (80,-97)  and (80,-91.5)  .. (100.2,-91.5);
  \draw[link=gtxTable]   (60,-110) .. controls (80,-110) and (80,-107)   .. (100.2,-107);
  \draw[link=gtxText]    (60,-140) .. controls (80,-140) and (80,-141)   .. (100.2,-141);

  \gtxElem{gtxHead}{6}{35}{54}{Heading}
  \gtxElem{gtxText}{6}{51}{54}{Paragraph P\textsubscript{1}}
  \gtxElem{gtxNote}{14}{69}{46}{Footnote}
  \filldraw[draw=gtxFloat, fill=gtxTint, line width=.75bp, dash pattern=on 1.5bp off 1bp,
    rounded corners=5bp] (6,-79) rectangle ++(54,-10);
  \node[lbl, font=\gtxSf{6}, text=gtxMuted] at (10,-86.1) {Float};
  \gtxElem{gtxCaption}{14}{97}{46}{Caption}
  \gtxElem{gtxTable}{14}{110}{46}{Table}
  \gtxElem{gtxText}{6}{140}{54}{Paragraph P\textsubscript{2}}

  \gtxBadge{gtxHead}{35}{1}
  \gtxBadge{gtxText}{52.5}{2}
  \gtxBadge{gtxNote}{70.25}{3}
  \gtxBadge{gtxCaption}{91.5}{1}
  \gtxBadge{gtxTable}{107}{2}
  \gtxBadge{gtxText}{124.5}{3}
  \gtxBadge{gtxText}{141}{4}
\end{tikzpicture}%

%% file: figures/error-examples.tex
\definecolor{gtxAccent}{HTML}{2D6CB0}
\definecolor{gtxInk}{HTML}{1A1D22}
\definecolor{gtxMuted}{HTML}{5C636E}
\definecolor{gtxRule}{HTML}{9AA1AB}
\definecolor{gtxColBg}{HTML}{EEF4FC}
\definecolor{gtxSep}{HTML}{E3E6EA}
\definecolor{gtxFlag}{HTML}{C8372D}
\definecolor{gtxPanel}{HTML}{F3F4F6}
\def\gbs{\char`\\}\def\glb{\char`\{}\def\grb{\char`\}}\def\gcf{\char`\^}
\def\gtxSf#1{\sffamily\fontsize{#1}{#1}\selectfont}
\def\gtxTt#1{\fontencoding{T1}\fontfamily{txtt}\fontsize{#1}{#1}\selectfont\frenchspacing}
\def\gtxFlagged#1{\textcolor{gtxFlag}{#1}}
\def\gtxGap{\makebox[.525em][c]{\textcolor{gtxFlag}{\raisebox{-.55em}{\fontsize{7}{7}\selectfont\gcf}}}}
\def\gtxErrRow#1#2#3{%
  \node[inner sep=0pt, anchor=base west, font=\gtxSf{7}\bfseries, text=#3] at (0,-#1-9) {#2};
  \node[tag] at (58,-#1-22.2) {page};
  \node[tag] at (58,-#1-34) {annotation};}
\def\gtxErrCell#1#2#3#4{%
  \node[inner sep=0pt, anchor=base west, font=\gtxSf{6}, text=gtxInk] at (#1,-#2-9) {#3};
  \node[inner sep=0pt, anchor=base east, font=\gtxSf{4.8}, text=gtxMuted] at (#1+210,-#2-9) {#4};
  \filldraw[fill=white, draw=gtxRule, line width=.4bp] (#1,-#2-12.5) rectangle ++(210,-15.5);
  \fill[gtxPanel] (#1,-#2-29) rectangle ++(210,-9);}
\def\gtxPageFont#1{\fontencoding{OT1}\fontfamily{cmr}\fontseries{m}\fontshape{n}%
  \fontsize{#1}{#1}\selectfont\nonfrenchspacing}
\def\gtxPage#1#2#3#4#5{%
  \node[inner sep=0pt, anchor=base west] at (#1,-#2-22.2)
    {\scalebox{.75}{\gtxPageFont{#3}\ifx\relax#4\relax\hbox{#5}\else\hbox to #4bp{#5}\fi}};}
\newsavebox\gtxHlBox
\def\gtxHl#1{\sbox\gtxHlBox{#1}%
  \rlap{\kern-1bp\tikz[baseline=0pt]\fill[gtxFlag!18, rounded corners=1.07bp]
    (0bp,-5.47bp) rectangle (\wd\gtxHlBox+2bp,10.67bp);}\usebox\gtxHlBox}
\def\gtxEnd#1#2{%
  \draw[gtxMuted, line width=.7bp] (#1,-#2-15) -- (#1,-#2-25.5);
  \node[inner sep=0pt, anchor=base west, font=\gtxSf{4.8}\itshape, text=gtxMuted] at (#1+3,-#2-22) {page ends};}
\def\gtxMark#1#2#3{%
  \node[inner sep=0pt, anchor=base, font=\gtxSf{6}, text=gtxMuted] at (#1,-#2-22.2) {#3};}
\def\gtxAnn#1#2#3{%
  \node[inner sep=0pt, anchor=base west, font=\gtxTt{5.6}, text=gtxInk] at (#1+3,-#2-35.4) {#3};}
\begin{tikzpicture}[x=1bp, y=1bp,
    tag/.style={inner sep=0pt, anchor=base east, font=\gtxSf{4.8}, text=gtxMuted}]
  \useasboundingbox (0,0) rectangle (495,-197);
  \fill[gtxColBg, rounded corners=2bp] (-3,-157.5) rectangle (498,-197);
  \foreach \y in {39.25,78.25,117.25} {\draw[gtxSep, line width=.5bp] (0,-\y) -- (495,-\y);}

  \gtxErrRow{0}{Nougat}{gtxInk}
  \gtxErrCell{64}{0}{Page split inside a word}{arXiv:2405.02310, p.\,4}
  \gtxPage{68.28}{0}{10}{164.30}{admit accurate solutions within their}
  \gtxEnd{196}{0}
  \gtxAnn{64}{0}{\dots\ admit accurate solutions within their \gtxFlagged{re}}
  \gtxErrCell{285}{0}{Diacritics lost}{arXiv:2408.07914, p.\,30}
  \gtxPage{289.39}{0}{12}{210.55}{Hellkvist, M., \gtxHl{\"Oz\c{c}elikkale}, A. \& \gtxHl{Ahl\'en}, A.}
  \gtxAnn{285}{0}{Hellkvist, M., \gtxFlagged{O}z\gtxFlagged{c}elikkale, A. \& Ahl\gtxFlagged{e}n, A.}

  \gtxErrRow{39}{DocGenome}{gtxInk}
  \gtxErrCell{64}{39}{Paragraph continued past the page end}{arXiv:2305.04053, p.\,11}
  \gtxPage{68.22}{39}{10.95}{213.93}{can go extinct, even though deterministically}
  \gtxEnd{233.5}{39}
  \gtxAnn{64}{39}{\dots\ deterministically \gtxFlagged{they could recover to some sustained levels} \dots}
  \gtxErrCell{285}{39}{Generated label missing}{arXiv:2412.10201, p.\,4}
  \gtxPage{289.91}{39}{10}{195.56}{\gtxHl{\fontseries{bx}\selectfont Lemma 3.2.}\hskip 5pt plus 1pt minus 1pt
    {\itshape Suppose that $f$ is an expansive}}
  \gtxAnn{285}{39}{\gtxGap Suppose that \$f\$ is an expansive homeomorphism. \dots}

  \gtxErrRow{78}{LaTeX Rainbow}{gtxInk}
  \gtxErrCell{64}{78}{Formula duplicated}{arXiv:2402.04164, p.\,2}
  \gtxPage{68.19}{78}{10.95}{198.21}{Since we assumed $a>0$ on \gtxHl{$\bar\Omega$}, we endow}
  \gtxAnn{64}{78}{Since we assumed \gbs(a>0\gbs)on \gbs(\gbs bar\glb\gbs Omega\grb\gbs)\gtxFlagged{\gbs(\gbs bar\glb\gbs Omega\grb\gbs)}, we endow}
  \gtxErrCell{285}{78}{Generated number missing}{arXiv:2402.04164, p.\,2}
  \gtxPage{289.19}{78}{10.95}{121.41}{so, by \gtxHl{(1)} and by direct}
  \gtxAnn{285}{78}{so, by (\gtxGap) and by direct computation}

  \gtxErrRow{117}{NVpdftex}{gtxInk}
  \gtxErrCell{64}{117}{Space after a hyphen at a line end}{arXiv:2301.09450, p.\,9}
  \gtxPage{68.68}{117}{10.95}{52.00}{of the one\gtxHl{-}}
  \gtxMark{117.5}{117}{$\hookleftarrow$}
  \gtxPage{127.28}{117}{10.95}{118.39}{step valuation mappings}
  \gtxAnn{64}{117}{\dots\ the parameters of the one-\gtxFlagged{\textvisiblespace}step valuation mappings}
  \gtxErrCell{285}{117}{Inline math as text with stray markup}{arXiv:2405.03496, p.\,16}
  \gtxPage{289.52}{117}{10}{116.31}{with $\kappa>0$ and \gtxHl{$0<\mathfrak{m}<1$}.}
  \gtxAnn{285}{117}{with \gbs(\gbs kappa>0\gbs) and \gtxFlagged{0\_\gbs<\_m\_\gbs<\_1}.}

  \gtxErrRow{158}{GroundTeX}{gtxAccent}
  \gtxErrCell{64}{158}{Equation number missing}{arXiv:2408.14476, p.\,7}
  \gtxPage{69.09}{158}{12}{87.27}{$\displaystyle 2\tilde\sigma_u=(\tilde\sigma_u+\tilde U)^2,$}
  \gtxMark{196}{158}{\dots}
  \gtxPage{254.03}{158}{12}{}{\gtxHl{(10)}}
  \gtxAnn{64}{158}{\$\$2\gbs tilde\gbs sigma\_u=(\gbs tilde\gbs sigma\_u +\gbs tilde U)\gcf 2,\$\$\gtxGap}
  \gtxErrCell{285}{158}{Unresolved reference inside a formula}{arXiv:2405.07649, p.\,10}
  \gtxPage{289.43}{158}{10}{122.10}{Thus, we get (from \gtxHl{$6\ -\ 7$}):}
  \gtxAnn{285}{158}{Thus, we get (from \$\gtxFlagged{\gbs ref\glb eq:5\grb} \gbs\ - \gbs\ \gtxFlagged{\gbs ref\glb eq:6\grb}\$):}
\end{tikzpicture}%